\documentclass[11pt]{article}
\usepackage[a4paper]{geometry}
\usepackage{solar}
\usepackage{tabularx}
\usepackage{booktabs}
\usepackage{multirow}
\usepackage{makecell}

\usepackage{graphicx}
\usepackage{hyperref}
\usepackage{amsmath}
\usepackage{amssymb}
\usepackage{xspace}
\usepackage{caption}
\usepackage{enumitem}
\usepackage[most]{tcolorbox}
\usepackage{algorithm}
\usepackage{algpseudocode}

\graphicspath{{figures/}}

\title{\huge Solar Delta Attention:\\ Channel-Grouped Decay Gates for\\ Chunkwise Delta-Rule Linear Attention}
\author{Sanghoon Kim$^{*}$, Han-Cheol Cho, Sehwan Joo, Seunggu Kang, Taesung Kim, Yunsu Kim, Wonho Song, Seonghoon Yang}
\contributorstatement{Pretraining Team, Upstage\\[2pt] $^{*}$Corresponding author: \href{mailto:limerobot@upstage.ai}{limerobot@upstage.ai}. The remaining authors are listed in alphabetical order by last name.}
\date{December 2026}
\website{https://github.com/UpstageAI/FlashSDA}

\begin{document}
\sloppy
\maketitle

\begin{abstract}
Recent linear attention models store past context in a fixed-size state, and a decay gate sets the fraction of the state retained at each step.
With one gate per head, as in Gated DeltaNet (GDN), each chunk's attention matrix is fast to compute: matrix multiplication (GEMM) gives the query-key dot product, and the decay, which is the same for all channels, is applied separately.
Kimi Delta Attention (KDA) raises the resolution of the decay gate to one per key channel and is reported to outperform GDN in the same setup.
However, when the decay differs across channels, as in KDA, GEMM requires multiplying it into the inputs in advance, a step that can overflow, so existing implementations compute part of the matrix elementwise.
Kimi K3 moves even this part to GEMM by placing a lower bound on the per-step decay, limiting how much the state can decay in one step.
Instead of a bound, we propose \textbf{Solar Delta Attention (SDA)}, which lowers the decay resolution only as far as needed for GEMM to compute the attention matrix without padding.
SDA places one decay gate on each group of 16 key channels in a head, so it computes each group's contribution to the matrix as in GDN and sums them to obtain the entire matrix with GEMM.
On 1.3B models trained on public data, SDA's training loss is within 0.1\% of KDA's in all three seeds despite the lower decay resolution.
On 35B hybrid models trained on public data with one seed per model, SDA's training loss and WikiText perplexity are also close to KDA's in both 8k pretraining and 256k continued pretraining.
Our Blackwell kernel, FlashSDA, runs forward+backward on 8k-token sequences about 3$\times$ faster than the reference KDA kernel of the Flash Linear Attention library.
In 8k pretraining of the 35B models, SDA with FlashSDA takes 24.3\% less wall-clock time than KDA with this reference kernel.
To support further research, we release the FlashSDA kernel code.
\end{abstract}

\section{Introduction}
\label{sec:introduction}

Large models such as Qwen3.8-Next, Kimi K3 and Nemotron 3~\citep{qiu2026qwen38next,kimiteam2026kimik3,nvidia2026nemotron3ultra} adopt a hybrid architecture to reduce the cost of training and inference on long contexts. This architecture replaces most softmax attention layers with linear attention from the Gated DeltaNet (GDN)~\citep{yang2025gateddelta} and Kimi Delta Attention (KDA)~\citep{kimiteam2025kimilinear} families or with state space models from the Mamba-2 family~\citep{dao2024transformers}. Recent linear attention models store past context in a fixed-size state, and a decay gate sets the fraction of the state retained at each step. KDA raises the resolution of the decay gate from one gate per head to one gate per key channel (a key channel is a component of each head's key vector and corresponds to one row of the state matrix). Kimi Linear, which introduced KDA, reports that in the same setup a hybrid model with KDA outperforms both a full attention model and a hybrid model with GDN (one decay gate per head).

In training and prefill, linear attention layers such as GDN and KDA split the sequence into chunks and compute the attention matrix within each chunk with GEMM. The attention matrix has one entry for each pair of tokens $(i,j)$ with $i \ge j$ in a chunk, and we call each such entry a pairwise term. A pairwise term is $\sum_c q_{i,c}\,k_{j,c}\,D_{ij,c}$, where $q_{i,c}$ and $k_{j,c}$ are the channel-$c$ components of the query of token $i$ and the key of token $j$, and $D_{ij,c}$ is the decay accumulated in that channel between the two tokens. When the decay is the same for all channels, as in GDN, $D_{ij,c}$ does not depend on $c$ and can be moved outside the sum over channels. The attention matrix is then fast to compute: GEMM first computes the dot product of query and key, $\sum_c q_{i,c}\,k_{j,c}$, and the decay is applied separately to the GEMM output, a step we call post-scale.

However, when the decay differs across channels, as in KDA, $D_{ij,c}$ cannot be moved outside the sum. To use GEMM, an implementation must write $D_{ij,c}$, for each channel, as the product of a query-side factor that depends only on $i$ and a key-side factor that depends only on $j$. It must then multiply the two factors into the query and the key in advance. The decay $D_{ij,c}$ between two tokens equals $\Gamma_{i,c}/\Gamma_{j,c}$, where $\Gamma_{i,c}$ is the cumulative decay from the start of the chunk to token $i$ and $\Gamma_{j,c}$ is the cumulative decay to token $j$. The chunkwise form of KDA therefore multiplies the query by $\Gamma_{i,c}$ and the key by the reciprocal $1/\Gamma_{j,c}$ in advance (fold). The cumulative decay $\Gamma_{j,c}$, however, can approach 0 within a chunk, and its reciprocal can then overflow. To avoid this overflow, existing implementations use secondary chunking~\citep{yang2024gated}, which further divides a chunk into sub-chunks. Pairs of tokens in different sub-chunks are folded relative to a sub-chunk boundary between the two tokens, not relative to the start of the chunk. The two factors multiplied into the query and the key are then both at most 1, so the fold does not overflow (\S\ref{sec:2.1}). Pairs within a sub-chunk have no sub-chunk boundary between their two tokens and are computed elementwise.

Kimi K3 identifies this elementwise computation as a major intra-chunk bottleneck and extends fold to the pairwise terms whose two tokens lie in the same sub-chunk. This fold can overflow because the per-step decay of KDA has no positive lower bound. K3 prevents the overflow by placing a lower bound on the per-step decay~\citep[\S2.1.1]{kimiteam2026kimik3}. This bound limits how much the state can decay in one step (\S\ref{sec:3.2}).

\begin{figure}[t]
\centering
\includegraphics[width=\linewidth]{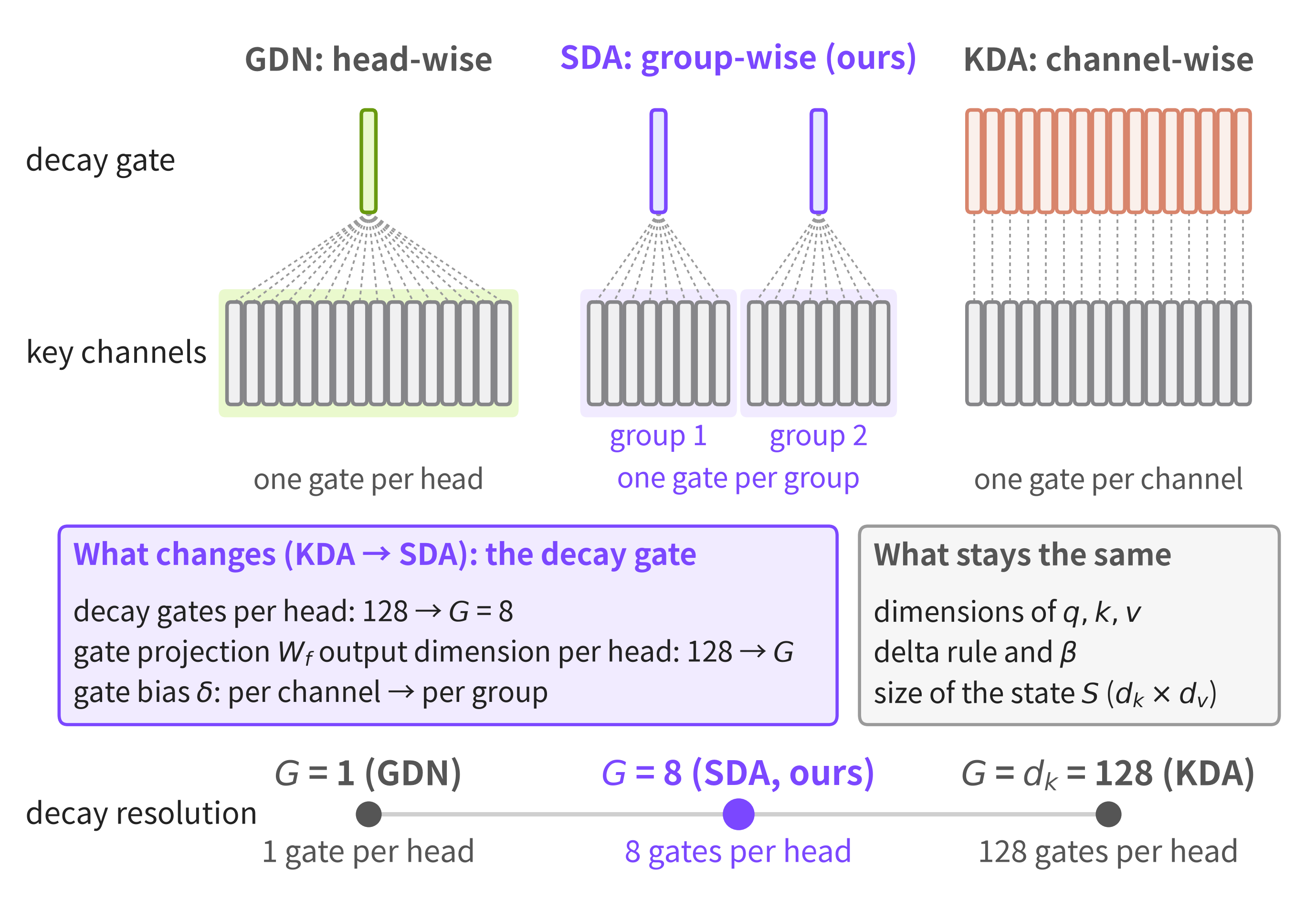}
\caption{The decay resolution axis from GDN ($G=1$) to KDA ($G=d_k$), and what changes from KDA to SDA and what stays the same. The top panels are drawn at reduced scale ($d_k=16$, with $G=2$ for SDA). We use $G=8$ at $d_k=128$ as the main design point and also measure $G=1$ in a 1.3B controlled experiment.}
\label{fig:gate_axis}
\end{figure}

As an alternative, we propose \textbf{Solar Delta Attention (SDA)}, which lowers the resolution of the decay gate instead of placing a lower bound as K3 does. SDA partitions the key channels into groups, and the channels in a group share one decay gate (Figure~\ref{fig:gate_axis}). Within a group, the shared decay can be moved outside the sum over the group's channels, so each group can use post-scale as in GDN. GEMM first computes the dot product of query and key over the channels of the group (a per-group partial GEMM), and the shared decay between tokens $i$ and $j$ is applied to the GEMM output. The per-group results are then summed. Post-scale does not overflow: unlike fold, it uses no reciprocal, and the decay it applies is at most 1. SDA can thus compute all pairwise terms within a chunk with GEMM and without a lower bound, and the resulting chunkwise computation is algebraically equivalent to the SDA recurrence (\S\ref{sec:3.2}).

We set the group size (the number of channels per group) to 16, which matches the reduction width of the dense bf16 matrix multiply-accumulate (MMA) instruction of Blackwell~\citep{nvidiaCutlassTcgen05}, that is, the number of channels that one such instruction sums over. With $d_k=128$ key channels, the number of decay gates per head drops from 128 to the number of groups, $G=8$. Eight groups per head is the highest decay resolution at which GEMM with this MMA instruction needs no padding (\S\ref{sec:3.3}). SDA lowers only the resolution of the decay gate and leaves $q/k/v$ and the state size unchanged (\S\ref{sec:3.1}).

Even when the resolution of the decay gate is lowered to the group level, SDA ($G=8$) stays close to KDA in quality. In a controlled experiment on public data, we train 1.3B pure linear models with a 4k context and three seeds per model. SDA ($G=8$) has a higher training loss than KDA in all three seeds, but the difference is within 0.1\%. By comparison, SDA ($G=1$), which reduces the decay gates to one per head, has a training loss 0.34--0.37\% higher than KDA's. The seed-mean WikiText perplexity is 15.60 for KDA, 15.57 for SDA ($G=8$) and 15.75 for SDA ($G=1$) (\S\ref{sec:6.2}(a)). In this experiment, training loss and WikiText perplexity are the metrics on which the difference between SDA ($G=1$) and KDA can be distinguished from seed variation. We therefore use them as the primary metrics for comparison across models (\S\ref{sec:6.1}).

We then check whether the primary metrics of SDA ($G=8$) stay close to those of KDA in a hybrid architecture and with a 256k context. For this check, we train two 35B hybrid models (softmax:linear = 1:3), KDA and SDA ($G=8$), on public data with the same seed and the same recipe. The training loss and WikiText perplexity of SDA ($G=8$) are close to those of KDA in both 8k pretraining and 256k continued pretraining (\S\ref{sec:6.2}(b), Table~\ref{tab:hybrid-35b}). We treat RULER as a secondary metric because we evaluate it with only one question set. On RULER, the model that scores higher depends on the context length. Because the 35B experiment has one seed per model, we cannot tell whether the differences between the two models exceed seed variation. We therefore do not interpret the size of these differences in the primary metrics and RULER scores, nor do we rank the two models by these results.

FlashSDA is our dedicated Blackwell kernel for SDA. For forward+backward on 8k-token sequences, FlashSDA is about 3$\times$ faster than the Flash Linear Attention (FLA) library's KDA kernel~\citep{yang2024fla}, the kernel we used to train the 35B KDA model. In 8k pretraining (100B tokens) of the 35B hybrid models, the SDA model with FlashSDA takes 24.3\% less end-to-end wall-clock time than the KDA model with the FLA KDA kernel. In 256k continued pretraining (20B tokens), the reduction in wall-clock time is 18.8\%. The SDA model also uses 14\% less peak memory than the KDA model at 8k and 15\% less at 256k (\S\ref{sec:6.5}). The speedup of about 3$\times$ and the reductions in wall-clock time and peak memory are relative to the FLA KDA kernel, a reference implementation. We did not compare against a channel-wise decay kernel that has no lower bound and is optimized to the same level as FlashSDA, so we do not interpret the whole speedup of about 3$\times$ as the contribution of grouping.

Systolic Linear Attention~\citep{amirkhanyan2026systolic}, a concurrent work that targets TPUs, also places one decay gate on each group of key channels and computes the pairwise terms within a chunk with per-group partial GEMMs followed by post-scale (\S\ref{sec:related}).

We summarize our contributions as follows.
\begin{itemize}
\item \textbf{Channel-grouped decay gates and group-level post-scale}: We partition the key channels into groups, and the channels in each group share one decay gate (\S\ref{sec:3.1}). We derive a chunkwise form that extends the post-scale of head-wise scalar decay kernels~\citep{dao2024transformers,yang2025gateddelta} to the group level and computes all pairwise terms within a chunk with GEMM, without a lower bound (\S\ref{sec:3.2}).
\item \textbf{FlashSDA}: We implement and release a Blackwell kernel (github.com/\allowbreak UpstageAI/\allowbreak FlashSDA, \S\ref{sec:flashsda}). The kernel builds on the pipeline of QwenLM's GDN kernel FlashQLA~\citep{qwenteam2026flashqla} and exploits the group structure. We report the measured wall-clock time and kernel speed in \S\ref{sec:6.5}.
\item \textbf{Controlled comparison along the decay resolution axis}: We compare models that differ in the resolution of the decay gate, all trained on public data. The comparison covers two scales: 1.3B models in a controlled experiment and 35B hybrid models. The primary metrics of SDA ($G=8$) are close to those of KDA at both scales (\S\ref{sec:6.2}).
\end{itemize}

\section{Background}
\label{sec:background}

\subsection{From linear attention to KDA}
\label{sec:lineage}

Our notation follows Kimi Linear~\citep{kimiteam2025kimilinear} and GDN2~\citep{hatamizadeh2026gdn2}: $q_t, k_t \in \mathbb{R}^{d_k}$, $v_t \in \mathbb{R}^{d_v}$, state $S_t \in \mathbb{R}^{d_k \times d_v}$, and output $o_t = S_t^\top q_t$ (with $H$ heads and the head index omitted). Every model in the lineage from additive linear attention to KDA updates the state in the form $S_t = (\text{transition})\,S_{t-1} + (\text{write})$. Table~\ref{tab:lineage} organizes this lineage along the two axes of forgetting and editing.

The delta rule of DeltaNet~\citep{schlag2021linear,yang2024parallelizing} erases the old value stored under the current key $k_t$ in proportion to $\beta_t$ and then writes the new value. GDN~\citep{yang2025gateddelta} extends the delta rule with a data-dependent scalar decay in the style of Mamba-2~\citep{dao2024transformers}. A single $\alpha_t$ per head decays the entire state at the same rate:
\begin{equation}
\label{eq:gdn}
S_t = \alpha_t\,(I - \beta_t k_t k_t^\top)\,S_{t-1} + \beta_t k_t v_t^\top,\qquad \alpha_t \in (0,1]
\end{equation}
KDA~\citep{kimiteam2025kimilinear} combines the delta rule with channel-wise decay, which Gated Linear Attention (GLA)~\citep{yang2024gated} used earlier. Because the decay differs across key channels, the state in some channels decays quickly and the state in other channels persists for a long time:
\begin{equation}
\label{eq:kda}
S_t = (I - \beta_t k_t k_t^\top)\,\mathrm{Diag}(\boldsymbol{\alpha}_t)\,S_{t-1} + \beta_t k_t v_t^\top,\qquad \boldsymbol{\alpha}_t \in (0,1]^{d_k}
\end{equation}
The log-decay parameterization of KDA is $g_t = -e^{A_h}\,\mathrm{softplus}(W_f x_t + \delta)$, $\boldsymbol{\alpha}_t = e^{g_t}$. Here $x_t$ is the token representation, $A_h$ is a per-head scalar, $W_f$ is a low-rank projection, and $\delta$ is a per-channel bias. Because the output of softplus has no upper bound, $g_t$ has no lower bound.

\begin{table}[t]
\centering
\caption{State updates and the two design axes (forgetting and editing) of the lineage from additive linear attention to KDA. For SDA, $g_t$ has one value per group, and $E$ is the matrix that broadcasts each group's value to the $d_k/G$ channels of that group (\S\ref{sec:3.1}).}
\label{tab:lineage}
\small
\setlength{\tabcolsep}{4pt}\renewcommand{\arraystretch}{1.15}
\resizebox{\ifdim\width>\textwidth\textwidth\else\width\fi}{!}{\begin{tabular}{lllcl}
\toprule
\textbf{Model} & \textbf{State update} & \thead[l]{Forgetting\\(decay)} & \thead[c]{Decay gates\\per head} & \thead[l]{Editing\\(delta)} \\
\midrule
Linear Attention & $S_{t-1} + k_t v_t^\top$ & -- & -- & -- \\
DeltaNet & $(I-\beta_t k_t k_t^\top)S_{t-1} + \beta_t k_t v_t^\top$ & -- & -- & scalar $\beta_t$ \\
GDN & $\alpha_t(I-\beta_t k_t k_t^\top)S_{t-1} + \beta_t k_t v_t^\top$ & scalar $\alpha_t$ & 1 & scalar $\beta_t$ \\
KDA & $(I-\beta_t k_t k_t^\top)\,\mathrm{Diag}(\boldsymbol{\alpha}_t)\,S_{t-1} + \beta_t k_t v_t^\top$ & \makecell[l]{channel-wise\\$\boldsymbol{\alpha}_t \in (0,1]^{d_k}$} & $d_k$ & scalar $\beta_t$ \\
\textbf{SDA (ours)} & $(I-\beta_t k_t k_t^\top)\,\mathrm{Diag}(E\,e^{g_t})\,S_{t-1} + \beta_t k_t v_t^\top$ & \makecell[l]{\textbf{group-wise} $E\,e^{g_t}$,\\$e^{g_t} \in (0, 1]^{G}$} & $G$ & scalar $\beta_t$ \\
\bottomrule
\end{tabular}}
\end{table}

\subsection{Chunkwise parallelization and the GEMM constraint of channel-wise decay}
\label{sec:2.1}

If we compute the per-step recurrence directly, we process tokens one at a time in sequence and therefore cannot exploit GPU parallelism. For training and prefill, chunkwise kernels group $C=64$ tokens into one chunk. They use the recurrence only between chunks (inter-chunk) and compute the terms within each chunk (intra-chunk) with matrix multiplications. The chunkwise form of KDA is the set of equations that expresses this computation (Kimi Linear Eq.~6--9, reproduced in Appendix~\S\ref{sec:equations}). We call the $g_t$ defined above ($= \log \boldsymbol{\alpha}_t \le 0$) the per-step log-decay and write the cumulative log-decay within the chunk as $\bar g_r = \sum_{s=1}^{r} g_s$ (with $\bar g_0 = 0$ and $r = 1,\dots,C$). The matrix $\boldsymbol{\Gamma}^{1 \to C}$ has size $C \times d_k$, and its row $r$ is $e^{\bar g_r}$, the cumulative decay from the chunk start through token $r$. The matrices $Q$ and $K$ also have size $C \times d_k$: row $r$ of $Q$ is the query $q_r$ of token $r$ in the chunk, and row $r$ of $K$ is the key $k_r$ of the same token. We write $\odot$ for the elementwise product and $/$ for elementwise division.

The intra-chunk attention matrix is the query-key matrix $A_{qk} \in \mathbb{R}^{C\times C}$, which enters the intra-chunk term of the output (Appendix Eq.~\eqref{eq:out}). The chunkwise form writes $A_{qk}$ as a matrix multiplication, but written entry by entry, $A_{qk}$ keeps the decay between two tokens ($D_{ij,c}$ in the introduction, hereafter the decay factor) inside the sum over channels:

\begin{equation}
\label{eq:entry}
A_{qk}[i,j] = \sum_{c} q_{i,c}\,k_{j,c}\;e^{\,\bar g_{i,c} - \bar g_{j,c}}\qquad (i \ge j)
\end{equation}

Each entry $A_{qk}[i,j]$ in Eq.~\eqref{eq:entry} is a pairwise term as defined in the introduction. The key-key matrix $A_{kk}$ has the form of $A_{qk}$ with $k$ in place of $q$ and with the row scaling $\beta_i$, and it keeps only the entries with $i > j$. The entries of $A_{kk}$ are also pairwise terms, and we call the computation that forms $A_{qk}$ and $A_{kk}$ the pairwise computation.

When the decay is the same for all channels, as in GDN, the decay factor can be moved outside the sum and applied separately to the GEMM output. In Eq.~\eqref{eq:entry}, by contrast, the decay factor stays inside the sum because it depends on the channel $c$, which is the reduction axis (the axis that is summed over). To compute $A_{qk}$ with GEMM, we have to fold the decay factor into the operands, as described in the introduction: we separate it into $e^{\bar g_i}\cdot e^{-\bar g_j}$ and multiply the operands by the two parts in advance ($\boldsymbol{\Gamma}^{1\to C}\odot Q$ and $K/\boldsymbol{\Gamma}^{1\to C}$). However, row $j$ of $K/\boldsymbol{\Gamma}^{1\to C}$, which is $e^{-\bar g_j} \odot k_j$, can overflow in channels whose cumulative log-decay is a large negative number.

Whether fold overflows depends on how much the cumulative log-decay decreases within the chunk. When we fold a whole chunk into a single GEMM, we split the decay factor $e^{\bar g_i-\bar g_j}$ of every pair at the same reference point $p$ (a position in the chunk) into a query-side factor $e^{\bar g_i-\bar g_p}$ and a key-side factor $e^{\bar g_p-\bar g_j}$ (the fold factors). The split $e^{\bar g_i}\cdot e^{-\bar g_j}$ of the previous paragraph uses the chunk start ($\bar g_0=0$) as the reference point $p$. Let $\rho=\bar g_1-\bar g_C$ be the decrease of the cumulative log-decay from the first to the last token of the chunk. In channels where $\rho$ exceeds about 177, at least one fold factor overflows wherever the reference point is placed (\S\ref{sec:3.2}). Using the 1.3B KDA model in Table~\ref{tab:main-fromscratch} (seed 42, step 23,842), we measured $\rho$ for every chunk of length 64 in eight 4,096-token windows of FineWeb-Edu~\citep{penedo2024fineweb}. Over all layers, 80.6\% of the (chunk, head) pairs contain at least one channel whose $\rho$ exceeds about 177.

Secondary chunking and the method of Kimi K3, both presented in the introduction, avoid this overflow. Secondary chunking further divides a chunk of length 64 into four 16-token sub-chunks. It folds only the pairs whose tokens belong to different sub-chunks, with a sub-chunk boundary between the two tokens as the reference point. The exponents of both fold factors are then at most 0, so this fold does not overflow. Pairs within the same sub-chunk are computed elementwise. The FLA KDA kernel, which we use as the reference implementation in our speed comparisons, uses this scheme. Dividing the sub-chunks further lets the same method fold more pairs without a lower bound, but each GEMM then covers fewer pairs. With one token per sub-chunk, the computation is the same as the elementwise one. K3, in contrast, places a lower bound on the per-step decay and extends fold to the terms within a 16-token sub-chunk (\S\ref{sec:3.2}).

\section{SDA: grouped decay gates and post-scale}
\label{sec:method}

\subsection{Definition}
\label{sec:3.1}

SDA changes only one thing in KDA, the resolution of the decay gate. Instead of one decay gate per key channel ($d_k$ gates), SDA has one per channel group ($G$ gates), and we call this gate the grouped decay gate. Group $m$ is the set of $d_k/G$ consecutive channels $\mathcal{C}_m = \{(m-1)\,d_k/G + 1, \dots, m\,d_k/G\}$, where $G$ is a divisor of $d_k$ ($1 \le G \le d_k$). The broadcast matrix $E \in \{0,1\}^{d_k \times G}$ has $E_{cm}=1$ if and only if channel $c$ belongs to group $m$. From this section on, $g_t \in (-\infty, 0]^{G}$ is the per-group per-step log-decay, and the per-channel decay is $\boldsymbol{\alpha}_t = E\,e^{g_t}$:

\begin{equation}
\label{eq:sda}
S_t = (I - \beta_t k_t k_t^\top)\,\mathrm{Diag}(E\,e^{g_t})\,S_{t-1} + \beta_t k_t v_t^\top,\qquad g_t \in (-\infty, 0]^{G}
\end{equation}

The matrix $\mathrm{Diag}(E\,e^{g_t})$ is a block-scalar diagonal matrix with one scalar per group. The update reduces to KDA (Eq.~\eqref{eq:kda}) at $G=d_k$, where $E=I$, and to GDN (Eq.~\eqref{eq:gdn}) at $G=1$, where $E=\mathbf{1}$ (the all-ones vector). Hence $G$ is a design variable on the decay resolution axis that connects GDN ($G=1$) and KDA ($G=d_k$) (Figure~\ref{fig:gate_axis}). Our main design point is $G=8$ at $d_k=128$, and \S\ref{sec:3.3} gives the rationale for this choice.

The vectors $q/k/v$, the $\beta_t$ of the delta rule, and the state matrix ($d_k \times d_v$) are the same as in KDA. We compute the per-step log-decay of SDA with $g_t = -e^{A_h}\,\mathrm{softplus}(W_f x_t + \delta)$, the same equation as the log-decay parameterization of KDA (\S\ref{sec:background}). SDA reduces the output dimension of the low-rank projection $W_f$ from $d_k$ to $G$ per head. In both KDA and SDA, the projection $W_f$ is a product of two matrices. The first reduces the input to 128 dimensions and the second maps it to the gate output dimension, so the rank of $W_f$ is at most 128. Between the two models, $W_f$ differs only in the output dimension of the second matrix. The gate bias $\delta$ likewise has one entry per group in SDA instead of one per channel in KDA. \S\ref{sec:flashsda} describes FlashSDA and what grouping enables in the kernel compared with channel-wise decay.

\subsection{Deriving post-scale: why it holds only within a group}
\label{sec:3.2}

With a grouped decay gate, the decay factor of the pairwise terms is constant over the channels of a group. For the entries of $A_{qk}$ with $i \ge j$, splitting the sum over channels into per-group partial sums moves the factor outside each partial sum, as in GDN. In the equations below, $\mathcal{C}_m$ is the set of channels in group $m$ and $\bar g^{(m)}$ is the cumulative log-decay of that group (\S\ref{sec:2.1}).

\begin{align}
A_{qk}[i,j] &= \sum_{c} q_{i,c}\,k_{j,c}\;e^{\,\bar g_{i,c} - \bar g_{j,c}}\qquad (i \ge j) && \text{\footnotesize channel-wise (Eq.~\eqref{eq:entry}): factor inside the sum}\nonumber\\
\label{eq:postscale}
A_{qk}[i,j] &= \boxed{\;\sum_{m=1}^{G} e^{\,\bar g^{(m)}_i - \bar g^{(m)}_j}\cdot\Big(\underbrace{\textstyle\sum_{c \in \mathcal{C}_m} q_{i,c}\,k_{j,c}}_{\text{partial GEMM of width } d_k/G}\Big)\;} && \text{\footnotesize group-wise: factor outside the sum}
\end{align}

Unlike fold, post-scale computes the GEMM first and applies the decay between two tokens afterward. We compute the per-group partial GEMMs on $q,k$ with no decay factor applied (for $G=8$ the width is 16, which matches the reduction width of the tensor core MMA, \S\ref{sec:3.3}). We then multiply entry $[i,j]$ of the $C \times C$ output tile of group $m$ by the decay factor between tokens $i$ and $j$, $D^{(m)}[i,j] = e^{\bar g^{(m)}_i - \bar g^{(m)}_j} \le 1$ (for $i \ge j$), and sum over the groups. The $C \times C$ matrix $D^{(m)}$ holds one value per token pair and is a different object from the cumulative decay $\boldsymbol{\Gamma}^{1\to C}$ of \S\ref{sec:2.1}, which has one row per token. This post-scale form has the following three properties.

\begin{itemize}
\item \textbf{No overflow by design}: The exponent is evaluated in one step as the difference of two scalars, and for $i \ge j$ its value is $\le 0$ by definition. Because $e^{\bar g^{(m)}_i}$ and $e^{-\bar g^{(m)}_j}$ are never formed separately, no positive exponent arises. When the difference of the two cumulative log-decays, $\bar g^{(m)}_i - \bar g^{(m)}_j$, becomes a large negative number, the exponential underflows to 0 rather than overflowing.
\item \textbf{Approximation-free in the algebraic sense}: By approximation-free we mean that the chunkwise computation is algebraically equivalent to the recurrence of Eq.~\eqref{eq:sda}, which places no lower bound on the log-decay. The term does not mean that the computation is free of finite-precision error (e.g., rounding in the fp32 prefix sum).
\item \textbf{No change to the remaining operations}: The forward substitution used for $(I+A_{kk})^{-1}$ is applied to the $C\times C$ triangular matrix after the group sum, so it is the same as in KDA. The inter-chunk terms have three per-token scales: $e^{\bar g_i}$, which multiplies $q$; $e^{\bar g_j}$, which multiplies $k$ when $W$ is formed (line 9 of Algorithm~\ref{alg:sda-fwd}); and $e^{\bar g_C - \bar g_j}$, which multiplies $k$ in the state update. With all three exponents $\le 0$, these scales do not overflow even with channel-wise decay, so SDA leaves them unchanged.
\end{itemize}

Because Eq.~\eqref{eq:sda} is Eq.~\eqref{eq:kda} with the per-channel decay set to $\boldsymbol{\alpha}_t = E\,e^{g_t}$, the chunkwise computation of SDA differs from the chunkwise form of KDA in one respect only: SDA computes $A_{qk}$ and $A_{kk}$ with Eq.~\eqref{eq:postscale} (Appendix~\S\ref{sec:equations}). The output $O$ of a chunk and the state $S'$ passed to the next chunk are therefore algebraically equal to those obtained by unrolling the recurrence of Eq.~\eqref{eq:sda}. At $G=1$, Eq.~\eqref{eq:postscale} is the same as the post-scale of head-wise scalar decay kernels~\citep{dao2024transformers,yang2025gateddelta}.

\textbf{Why a single GEMM over a whole chunk can overflow under channel-wise decay without a lower bound.} Under channel-wise decay, post-scale does not hold algebraically, and with fold we cannot rule out overflow without a lower bound. In this paragraph and the next, $\bar g$ is the per-channel cumulative log-decay of \S\ref{sec:2.1}, and from (2) on we omit the channel index $c$. (1) Post-scale, which multiplies the output, holds only when the factor does not vary along the reduction axis. The channel-wise factor $e^{\bar g_{i,c}-\bar g_{j,c}}$ depends on all three indices $(i,j,c)$, whereas in the GEMM output tile the index $c$ has already been summed out and is no longer available. (2) In fold, which multiplies the operands in advance, we pick a reference point $p$ and split the decay factor into a product of two factors, $e^{\bar g_i - \bar g_j} = e^{\bar g_i - \bar g_p}\,e^{\bar g_p - \bar g_j}$. For both exponents to be $\le 0$ regardless of the log-decay values, $p$ must satisfy $j \le p \le i$, but no fixed $p$ satisfies this condition for all pairs $(i,j)$ in a chunk. If we compute all pairs in a single GEMM, some pairs therefore violate this condition. For such a pair, one of the two exponents is positive whenever the per-step log-decay differs from 0 for at least one step between $p$ and the interval $[j,i]$.

With fold, we multiply every row of $Q$ and $K$ by a factor before the GEMM. Two of these factors are the query-side factor of the first token, $e^{\bar g_1-\bar g_p}$, and the key-side factor of the last token, $e^{\bar g_p-\bar g_C}$. Their exponents sum to $\rho=\bar g_1-\bar g_C$, the decrease defined in \S\ref{sec:2.1}. For any reference point, one of the two exponents is therefore at least $\rho/2$. Because bf16 and fp32 represent values up to about $e^{88.7}$, a fold factor overflows once $\rho$ exceeds about 177, even at the best reference point. Without a lower bound on the per-step log-decay, $\rho$ has no upper bound, so no choice of reference point can guarantee the absence of overflow. Even in the trained 1.3B KDA model, $\rho$ exceeds about 177 in some channels (\S\ref{sec:2.1}).

\textbf{Trade-off between a decay lower bound (K3) and grouping (SDA).} Kimi K3 places the lower bound $g_{\min}=-5$ on the per-channel per-step log-decay by parameterizing it as $g_{\min}\,\mathrm{sigmoid}(e^{A_h} z_t)$, where $z_t = W_f x_t + \delta$ is the per-channel decay logit, the same as in KDA. Because of this lower bound, the cumulative log-decay decreases by no more than $16\times5=80$ from the start boundary of a 16-token sub-chunk to its last token. When fold uses this boundary as the reference point, the fold factors do not exceed the largest value that bf16 and fp32 represent (about $e^{88.7}$). K3 therefore extends fold to the terms within a sub-chunk and carries out the entire pairwise computation of a chunk with GEMM~\citep[\S2.1.1]{kimiteam2026kimik3}. SDA also carries out this computation with GEMM, but the two methods make different trade-offs. K3 limits how much each component of the state can decay in one step, and SDA lowers the decay resolution along the channel axis from 128 to 8 decay gates per head. Table~\ref{tab:main-fromscratch} reports the 1.3B results of the lower-bound model, which uses K3's gate function (\S\ref{sec:6.2}(a)).

\textbf{SDA chunkwise forward.} Algorithm~\ref{alg:sda-fwd} lists the chunkwise computation of SDA in order: the per-group partial GEMMs, post-scale, the group sum, and the triangular solve. With head-wise scalar decay, a kernel can carry out the triangular solve without the decay and apply the decay afterward, as FlashQLA does. However, this separation does not hold in general for the matrix obtained after the group sum (Appendix~\S\ref{sec:equations}). Algorithm~\ref{alg:sda-fwd} therefore applies forward substitution directly to this matrix (line 8). In \S\ref{sec:flashsda}, we describe the FlashSDA kernels that implement Algorithm~\ref{alg:sda-fwd}.

\begin{algorithm}[t]
\caption{SDA chunkwise forward for one chunk (length $C$, one head).}
\label{alg:sda-fwd}
\begin{algorithmic}[1]
\Statex \hspace*{-\leftmargin}\parbox[t]{\dimexpr\linewidth+\leftmargin\relax}{\textbf{Input:} $Q,K\in\mathbb{R}^{C\times d_k}$, $V\in\mathbb{R}^{C\times d_v}$, group log-decay $g\in(-\infty,0]^{C\times G}$, $\boldsymbol{\beta}\in\mathbb{R}^{C}$, incoming state $S\in\mathbb{R}^{d_k\times d_v}$\strut}
\Statex \hspace*{-\leftmargin}\parbox[t]{\dimexpr\linewidth+\leftmargin\relax}{\textbf{Output:} chunk output $O\in\mathbb{R}^{C\times d_v}$, state passed to the next chunk $S'\in\mathbb{R}^{d_k\times d_v}$\strut}
\Statex \hspace*{-\leftmargin}\parbox[t]{\dimexpr\linewidth+\leftmargin\relax}{\textbf{Notation:} $\mathcal{C}_m$ is the set of channels in group $m$ ($d_k/G$ channels). $\boldsymbol{\Gamma}^{1\to C}$ is the cumulative decay of \S\ref{sec:2.1}, row $r$ of $\boldsymbol{\Gamma}^{r\to C}$ is $e^{\bar g_C - \bar g_r}$, and $\boldsymbol{\gamma}_{C} = e^{\bar g_C}$. All three are per-group values broadcast to the channels.\strut}
\Statex \vspace{-0.15\baselineskip}\hspace*{-\leftmargin}\rule{\dimexpr\linewidth+\leftmargin\relax}{0.4pt}\vspace{-0.1\baselineskip}
\State $\bar g \gets \mathrm{cumsum}_t(g)$ \Comment{cumulative log-decay within the chunk, $C\times G$ scalars, fp32}
\Statex \textbf{Pairwise computation with post-scale (specific to SDA)}
\For{$m = 1,\dots,G$} \Comment{per-group partial GEMM, width $d_k/G = 16$}
  \State $P^{(m)} \gets Q_{:,\mathcal{C}_m}\,K_{:,\mathcal{C}_m}^{\top}$,\quad $R^{(m)} \gets K_{:,\mathcal{C}_m}\,K_{:,\mathcal{C}_m}^{\top}$ \Comment{$q,k$ with no decay factor applied}
  \State $D^{(m)}[i,j] \gets \exp\!\big(\bar g^{(m)}_i - \bar g^{(m)}_j\big)$ for $i \ge j$, else $0$ \Comment{difference of two scalars, exponent $\le 0$}
\EndFor
\State $A_{qk} \gets \mathrm{Tril}\big(\sum_m D^{(m)} \odot P^{(m)}\big)$ \Comment{post-scale, then sum over groups}
\State $A_{kk} \gets \mathrm{Diag}(\boldsymbol{\beta})\,\mathrm{StrictTril}\big(\sum_m D^{(m)} \odot R^{(m)}\big)$ \Comment{scales row $i$ by $\beta_i$}
\Statex \textbf{Triangular solve, chunk output and state update (same as KDA)}
\State $M \gets (I + A_{kk})^{-1}\,\mathrm{Diag}(\boldsymbol{\beta})$ \Comment{$C \times C$ triangular solve, forward substitution}
\State $W \gets M\,(\boldsymbol{\Gamma}^{1\to C} \odot K)$,\quad $U \gets M V$ \Comment{per-token scale, exponent $\le 0$}
\State $O \gets A_{qk}\,(U - W S) + (\boldsymbol{\Gamma}^{1\to C} \odot Q)\,S$
\State $S' \gets \mathrm{Diag}(\boldsymbol{\gamma}_{C})\,S + (\boldsymbol{\Gamma}^{r\to C} \odot K)^{\top}(U - W S)$ \Comment{state update}
\State \Return $O,\ S'$
\end{algorithmic}
\end{algorithm}

\subsection{Efficiency and the choice of group size}
\label{sec:3.3}

For one output entry, the $G$ per-group partial GEMMs of SDA together take as many FLOPs as the GEMM that the FLA KDA kernel uses for the terms between sub-chunks. Beyond the GEMMs, SDA adds only $G$ exp evaluations of the decay factor, $G$ multiplications by it and $G$ group-sum additions per output entry. For one chunk and one head, SDA evaluates this exp $G$ times for each entry of $A_{qk}$ with $i \ge j$, which gives $G \cdot C(C+1)/2 = 16{,}640$ exp evaluations. SDA does not need the secondary chunking of the FLA KDA kernel. Because secondary chunking computes the $4\times(16\cdot17/2)=544$ pairs within the four sub-chunks elementwise over 128 channels, it evaluates the exp of the decay factor once per pair and channel for the same $A_{qk}$, 69,632 times in total. SDA therefore needs about one quarter as many exp evaluations for this $A_{qk}$ as secondary chunking uses for the pairs within the sub-chunks.

To lower the decay resolution only as far as GEMM requires, we match the group size (the number of channels per group, $d_k/G$) to the reduction width of the tensor core. Blackwell's dense bf16 \texttt{tcgen05.mma} instruction, which FlashSDA uses, has a reduction width of 16~\citep{nvidiaCutlassTcgen05}. With $d_k=128$ and $G=8$, the group size of 16 matches this width and no padding is needed. Splitting the groups more finely preserves the algebraic equivalence, but with the current kernel, which uses this MMA instruction, finer groups require padding or a kernel redesign. $G=8$ is therefore the highest decay resolution at which GEMM can be computed with this MMA instruction without padding.

\section{FlashSDA implementation}
\label{sec:flashsda}

FlashSDA is an SDA-specific kernel pipeline for Blackwell (B200), implemented in TileLang~\citep{wang2025tilelang}, and we release its code at github.com/\allowbreak UpstageAI/\allowbreak FlashSDA. We design it for chunk size $C=64$, $d_k=d_v=128$, $G=8$ and bf16. The FlashSDA code is derived from FlashQLA~\citep{qwenteam2026flashqla}, QwenLM's public GDN kernel. Within this code, our contribution consists of three SDA-specific components built on top of FlashQLA. The first is \texttt{pair\_solve} and its backward kernel \texttt{pair\_grad}: \texttt{pair\_solve} extends FlashQLA's \texttt{kkt\_solve} with the per-group partial GEMMs and post-scale. The second is \texttt{transition\_operator}, a kernel mode that computes the transition matrix under the grouped decay gate. The third is the per-group fp32 summation of the gate gradient $dg$ inside \texttt{pair\_grad}. This summation adds terms that nearly cancel under strong decay, without first rounding them to bf16.

The forward pipeline splits Algorithm~\ref{alg:sda-fwd} into three consecutive kernels: \texttt{chunk\_local\_cumsum} handles line 1, \texttt{pair\_solve} lines 2--8, and \texttt{fused\_fwd} lines 9--11. The backward pipeline also consists of three kernels, which follow the same decomposition in reverse order.

\textbf{Scope of verification.} In the 35B experiment, we trained KDA with the FLA KDA kernel and SDA ($G=8$) with FlashSDA (\S\ref{sec:6.1}(ii)). We therefore checked whether the two kernels compute the same function for SDA ($G=8$) by comparing their negative log-likelihood (NLL) and gradients. For the NLL comparison, we used the weights of an SDA ($G=8$) model that has the same 35B hybrid backbone but was trained with different data and a different setup. On held-out documents of length 64k, the mean NLL difference between the two kernels is $7\times10^{-5}$. For the gradient comparison, we ran both kernels in bf16 on one randomly initialized layer of the 35B configuration with a random input of length 8k. Against the fp32 FLA implementation, their input gradients have comparable relative errors: $1.7\times10^{-2}$ for the FLA KDA kernel and $1.6\times10^{-2}$ for FlashSDA. Appendix~\S\ref{sec:app-serving} describes the weights and the setup of both comparisons.

\textbf{Sequence segmentation.} For a long sequence with a batch size of 1, FlashSDA follows FlashQLA's intra-card context parallelism. It splits the sequence into segments that run in parallel and links the states at the segment boundaries without approximation, using a scan of the transition matrices computed by \texttt{transition\_operator}. On random inputs of length 256k, the relative L2 difference between segmentation on and off is at most $4.4\times10^{-3}$ for the output and at most $6.0\times10^{-3}$ for the gradients (Appendix~\S\ref{sec:app-serving}). In Table~\ref{tab:kernel-4way}, segmentation is applied only to FlashSDA in the two 1$\times$256k rows.

\textbf{Serving integration.} In vLLM~\citep{kwon2023vllm} and SGLang~\citep{zheng2024sglang}, we replace the prefill kernel with FlashSDA through plugins that do not modify the source of either framework. Appendix~\S\ref{sec:app-serving} reports a numerical comparison of the SGLang serving path with the training code. The plugin code is not part of this release. As for decode, the state size and the per-token computation are the same as in KDA, so we limit the efficiency claims of this paper to training and prefill. We did not measure the end-to-end prefill speed in serving. Our evidence for the prefill efficiency claim is the kernel runtime of the forward pass alone (\S\ref{sec:6.5}).

\textbf{What grouping enables in the kernel, and the scope of the speedup.} Because of grouping, \texttt{pair\_solve} computes every pairwise term within a chunk, including the terms within a sub-chunk, with per-group partial GEMMs (MMA) followed by post-scale. With channel-wise decay, post-scale does not hold, so these terms cannot be computed this way. If we compute the terms within a sub-chunk with fold instead, we cannot rule out overflow without a lower bound (\S\ref{sec:3.2}). This constraint comes from the structure of a channel-wise decay gate without a lower bound and does not depend on how well the implementation is optimized. FlashSDA is about 3$\times$ faster than the FLA KDA kernel for forward+backward on 8k-token sequences (\S\ref{sec:6.5}). That said, we did not measure separately how much of the speedup comes from the structural difference between the two kernels and how much from the difference in their level of optimization. We therefore do not interpret the whole speedup of about 3$\times$ as the contribution of grouping (\S\ref{sec:limitations}).

\section{Experiments}
\label{sec:experiments}

\begin{figure}[t]
\centering
\includegraphics[width=\linewidth]{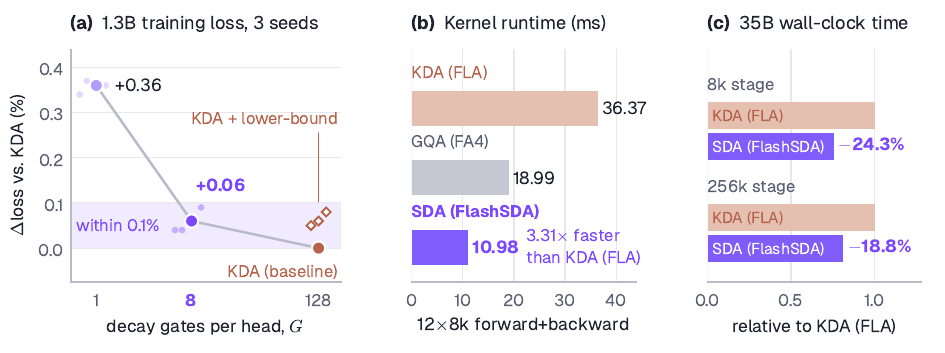}
\caption{Summary of the results. (a) Relative difference in training loss ($\Delta$loss) from the KDA run of the same seed in the 1.3B controlled experiment, against the number of decay gates per head. Small dots are the per-seed values of SDA ($G=1$ and $G=8$) and large dots their seed means; open diamonds are the per-seed values of KDA + lower-bound (\S\ref{sec:6.1}(i)), and the dot at $G=128$ is KDA, the baseline. Per-seed markers are spread sideways for visibility. The solid line connects the means, and the shaded band marks 0--0.1\% (Table~\ref{tab:main-fromscratch}, Appendix Table~\ref{tab:app-seeds}). (b) Kernel runtime for forward+backward at 12$\times$8k on a B200 (Table~\ref{tab:kernel-4way}); FlashKDA is omitted because its public repository provides only the forward pass. (c) Training wall-clock time of SDA ($G=8$) with FlashSDA in the 35B hybrid, relative to KDA with the FLA KDA kernel (Table~\ref{tab:train-tps}).}
\label{fig:results}
\end{figure}

This section compares KDA and SDA ($G=8$), and at 1.3B also SDA ($G=1$), which reduces the decay gates to one per head. We report three results. First, in the 1.3B controlled experiment, SDA ($G=8$) has a higher training loss (a primary metric) than KDA in all three seeds, but the difference is within 0.1\% (Figure~\ref{fig:results}(a)). The seed-mean WikiText perplexity is 15.57 for SDA ($G=8$) vs. 15.60 for KDA (\S\ref{sec:6.2}(a)). Second, in the 35B hybrid trained on public data, the primary metrics of SDA ($G=8$) are close to those of KDA in both 8k pretraining and 256k continued pretraining (\S\ref{sec:6.2}(b)). Third, FlashSDA is faster than the FLA KDA kernel, and in 35B training, SDA ($G=8$) trained with FlashSDA has a shorter wall-clock time than KDA (\S\ref{sec:6.5}, Figure~\ref{fig:results}(b) and (c)).

\subsection{Experimental setup}
\label{sec:6.1}

We describe (i) the 1.3B controlled experiment, (ii) the 35B hybrid, (iii) efficiency, (iv) evaluation and (v) the primary and secondary metrics. Throughout, the FLA KDA kernel refers to FLA's chunkwise KDA kernel. In 35B training and in the kernel benchmark (Table~\ref{tab:kernel-4way}), we used the \texttt{fla} 0.5.1 version of this kernel for KDA and used FlashSDA for SDA. In 35B training, the entire backward pass of the FLA KDA kernel ran in the Triton~\citep{tillet2019triton} implementation. However, in the kernel benchmark and in most of the 1.3B runs, one of the kernels that make up the backward pass ran in FLA's TileLang implementation (Appendix~\S\ref{sec:app-setup}). The kernel benchmark also includes FlashKDA, MoonshotAI's CUTLASS KDA kernel, whose public repository provides only the forward pass~\citep{moonshot2026flashkda}.

\textbf{(i) 1.3B setup with public data and the GDN2 protocol (controlled experiment).} We followed the protocol of GDN2~\citep{hatamizadeh2026gdn2}. We trained pure linear models with 24 layers, hidden size 2,048, $H=16$ and $d_k=d_v=128$ on 100B tokens of FineWeb-Edu with a training context of 4k, and all models used the same recipe. We compared three models: KDA, SDA ($G=8$) and SDA ($G=1$). We added two reference models. One is GDN2, the model whose protocol we followed; it has separate channel-wise erase and write gates. The other, the lower-bound model, replaces the decay gate function of KDA with the gate function of K3, which has a lower bound (\S\ref{sec:3.2}). So that we can compare the differences across models against the variation across seeds, we trained each of the three models and the lower-bound model three times, with seeds 42, 43 and 44. We trained GDN2 once, with seed 42. Each run ended at step 23,842. The seed determines both the parameter initialization and the data order, so models with the same seed were trained on the data in the same order.

The gate initialization ($A_h \sim \log U(1,16)$) is the same for the three models. In the 1.3B controlled experiment, all three models used the FLA KDA kernel (\texttt{fla} 0.5.2), with the grouped decay gate of SDA broadcast to channels. The only architectural difference among the three models is the output dimension of the decay gate. The lower-bound model differs from KDA in its gate function. We initialized $A_h$ with FLA's default for that gate function, so the lower-bound model also differs from KDA in this initialization (Appendix~\S\ref{sec:app-lb}).

Because each optimizer step used 4.2M tokens, 8$\times$ as many as in the GDN2 paper, we reselected the learning rate with a short sweep and used the same value ($2.5\times10^{-3}$) for all models. Under the same benchmark definitions, we compared our KDA (average over three seeds, Table~\ref{tab:main-fromscratch}) with the KDA reported in the GDN2 paper~\citep[Table~2]{hatamizadeh2026gdn2}. Our KDA has lower WikiText perplexity (15.6 vs. 16.8) and lower LAMBADA perplexity (9.9 vs. 11.7). It also has a higher average of nine commonsense benchmarks (54.9 vs. 52.3). These numbers give no sign that our changes to the number of tokens per optimizer step and to the learning rate disadvantaged the models. That said, the GDN2 paper uses a different data sample and a different recipe, and it does not state its tokenizer. For these reasons, we use this comparison only as a check of the recipe and do not claim that our results are better or worse than externally reported numbers. Appendix~\S\ref{sec:app-setup} gives the detailed setup.

\textbf{(ii) 35B hybrid (public data).} This experiment checks whether the primary metrics of SDA ($G=8$) are also close to those of KDA in a hybrid architecture and with a 256k context. We trained two models, KDA and SDA ($G=8$), that differ only in the linear attention layers of the 35B hybrid backbone. We trained each model with one seed, and both models used the same seed and initialization scheme, the same data order and the same hyperparameters. Appendix~\S\ref{sec:app-setup} lists the optimizer, learning rate and hardware. The backbone has 40 layers and repeats a [linear $\times$3, softmax $\times$1] unit 10 times. The softmax attention layers use grouped-query attention (GQA)~\citep{ainslie2023gqa} without positional encoding, and the backbone uses MoE layers with 256 routed experts, 1 shared expert and top-8 routing. The model has 33.5B parameters in total, of which 2.3B are used per token. The tokenizer, the parameterization of linear attention and the gate initialization are the same as in (i). SDA ($G=8$) changes only the output dimension of the decay gate, from 128 per head to 8.

We trained in two stages. In the 8k pretraining stage, we trained on the same FineWeb-Edu sample as in (i) with an 8k context at 16.8M tokens per step for 5,960 steps (100B tokens). In the 256k continued pretraining stage, we started from the final weights of the 8k stage and trained on 11 text subsets of ProLong~\citep{gao2025prolong} with a 256k context for 1,200 steps (20B tokens). To reduce the cost of softmax attention, we switched the softmax attention layers to block-wise sparse attention~\citep{yuan2025nsa,lu2025moba} from the 256k stage on, without adding parameters. For each query token, this sparse attention selects 32 blocks of 128 tokens each and computes attention only over those blocks and the first 256 tokens of the sequence (Appendix~\S\ref{sec:app-setup}). We applied the same sparse attention configuration to the two models. We evaluated both models at the last checkpoint of each stage (Appendix~\S\ref{sec:app-setup}).

Since the two models were trained with different kernels, the quality comparison assumes that, for SDA ($G=8$), FlashSDA and the FLA KDA kernel compute the same function. We check this numerical equivalence in \S\ref{sec:flashsda} and Appendix~\S\ref{sec:app-serving}. We ran the 35B evaluations of both models with SGLang~\citep{zheng2024sglang} serving, so the comparison also assumes that SGLang serving computes the same function as the training code. With the step-1,000 weights of the 8k stage, the difference in mean NLL between the training code and SGLang is at most $9\times10^{-4}$ for both models (Appendix~\S\ref{sec:app-serving}).

\textbf{(iii) Efficiency.} In the kernel benchmark, we measured only the attention kernel of GQA and the linear attention kernels of KDA and SDA, on one B200 in bf16, with $H=24$ ($H_{kv}=4$), head dimension 128 and $G=8$.

\textbf{(iv) Evaluation.} We evaluated the 1.3B models on WikiText~\citep{merity2017wikitext} and LAMBADA~\citep{paperno2016lambada} perplexity, the average of nine commonsense reasoning benchmarks as defined by GDN2, and six recall benchmarks (SWDE, FDA, SQuAD, TriviaQA, NQ and DROP)~\citep{arora2024based}. We scored the recall benchmarks by whether the generated output contains the answer string. We evaluated the 35B models on the same perplexity metrics and benchmarks. We did not run long-context evaluations on the 1.3B models, which we trained with a 4k context.

We evaluated the long-context performance of the 35B models with the 13-task average of RULER~\citep{hsieh2024ruler}. We used evaluation lengths of 8k, 32k, 128k and 256k, and we evaluated the models of the 8k stage only at 8k and 32k. In evaluation, the models of the 256k stage used the same sparse attention as in training. We generated a single question set with the same tokenizer as in (i), matching the question lengths to the context lengths. It has 50 questions per task. RULER poses each task as an instruction to be answered, but the models evaluated here were only pretrained, without supervised fine-tuning. RULER scores may therefore depend not only on long-context ability but also on how well a model follows the instruction format, and this applies to every model evaluated here.

\textbf{(v) Primary and secondary metrics.} In the 1.3B controlled experiment, the difference between SDA ($G=1$) and KDA on training loss and WikiText perplexity is larger than the variation across seeds (Table~\ref{tab:main-fromscratch}, Appendix Table~\ref{tab:app-seeds}). In contrast, on LAMBADA perplexity, the nine commonsense benchmarks and the six recall benchmarks, the difference between the two models is comparable to or smaller than the standard deviation across seeds (Table~\ref{tab:main-fromscratch}). We therefore use training loss and WikiText perplexity, the two metrics on which this difference can be distinguished from seed variation, as the primary metrics for comparison across models and use the other three metrics as secondary metrics. We also treat RULER as a secondary metric because we evaluated it with only one question set.

\subsection{Quality: decay resolution}
\label{sec:6.2}

\textbf{(a) 1.3B controlled experiment (three seeds per model): in all three seeds, KDA has the lowest training loss of the three models, followed by SDA ($G=8$) and then SDA ($G=1$).} Table~\ref{tab:main-fromscratch} reports the results of the 1.3B models trained for 100B tokens on public data with the GDN2 protocol as means over three seeds, and gives the standard deviation for every metric except training loss and $\Delta$loss. Since the loss at a particular step cannot be compared across seeds, which have different data orders, we report training loss as the average of the losses at steps 20,000, 20,050, \ldots, 23,800 (77 steps in the last 16.1B tokens of training). We define $\Delta$loss as the relative difference in loss from the KDA run of the same seed, computed at each of these 77 steps and averaged over them. The $\Delta$loss column of Table~\ref{tab:main-fromscratch} instead gives the relative difference between each model's training loss in the table and KDA's; for the models with three seeds, it agrees with the seed mean of the per-seed $\Delta$loss to two decimal places.

Relative to KDA, the training loss of SDA ($G=8$) is higher by 0.04\% for seed 42, 0.04\% for seed 43 and 0.09\% for seed 44. For SDA ($G=1$), the training loss is higher by 0.34\% for seed 42, 0.37\% for seed 43 and 0.36\% for seed 44. The seed-mean WikiText perplexity is 15.60 for KDA and 15.57 for SDA ($G=8$), a difference of less than 0.1. SDA ($G=1$) has higher WikiText perplexity than both of these models in all three seeds (Appendix Table~\ref{tab:app-seeds} lists the per-seed values).

In contrast, on the secondary metrics, the differences between the means of the three models are within 0.73 on LAMBADA perplexity, within 0.5 percentage points (pp) on the nine commonsense benchmarks and within 0.6 pp on the six recall benchmarks. These differences are about the size of the standard deviation across seeds (0.30--0.63 on LAMBADA perplexity, 0.5--0.8 pp on commonsense and 0.3--0.8 pp on recall). On LAMBADA perplexity and the six recall benchmarks, the order of the models also does not follow the order of training loss. We therefore do not rank the models by the secondary metrics.

The gate of the lower-bound model (a reference model) and the gate of SDA ($G=8$) both allow the entire pairwise computation of a chunk to be carried out with GEMM, but they make different trade-offs (\S\ref{sec:3.2}). A lower bound on the decay limits how much each component of the state can decay in one step, whereas SDA leaves this amount unrestricted and instead lowers the decay resolution along the channel axis. Relative to KDA, the training loss of the lower-bound model is higher by 0.05\% for seed 42, 0.06\% for seed 43 and 0.08\% for seed 44. In all three seeds, the lower-bound model and SDA ($G=8$) differ in $\Delta$loss by at most 0.02 pp, and which of the two has the larger $\Delta$loss varies across seeds (Appendix Table~\ref{tab:app-seeds}). Training loss therefore does not determine the order of these two models, but SDA ($G=8$) has lower WikiText perplexity than the lower-bound model in all three seeds (15.57 vs. 15.70 on average).

We trained GDN2 with a single seed (42), and its training loss is within 0.1\% of KDA's for the same seed. However, because GDN2 has 14\% more parameters than KDA, we do not compare it with the other models on equal terms.

\begin{table}[t]
\centering
\caption{Results of the 1.3B controlled experiment (\S\ref{sec:6.1}(i)). Among KDA, SDA ($G=8$) and SDA ($G=1$), training loss is lowest for KDA and highest for SDA ($G=1$) in all three seeds, and the difference between SDA ($G=8$) and KDA is within 0.1\% (Appendix Table~\ref{tab:app-seeds} lists the per-seed values). KDA, SDA ($G=8$), SDA ($G=1$) and KDA + lower-bound (the lower-bound model in the text) are averaged over three runs with seeds 42, 43 and 44, and GDN2 is a single run with seed 42. All metrics except training loss and $\Delta$loss also show the standard deviation across the three seeds. Training loss is the average of the losses at steps 20,000, 20,050, \ldots, 23,800. $\Delta$loss is the relative difference from KDA, computed from the training losses in this table (a positive value means a higher loss than KDA). Commonsense avg is the average over 9 benchmarks and recall avg over 6 (\S\ref{sec:6.1}(iv)). KDA + lower-bound is a reference model that differs from KDA in its gate function and its initialization of $A_h$ (Appendix~\S\ref{sec:app-lb}).}
\label{tab:main-fromscratch}
\small
\setlength{\tabcolsep}{3.5pt}
\resizebox{\ifdim\width>\textwidth\textwidth\else\width\fi}{!}{\begin{tabular}{lrrrrrrr}
\toprule
 & & \multicolumn{3}{c}{\textbf{primary metrics}} & \multicolumn{3}{c}{\textbf{secondary metrics}} \\
\cmidrule(lr){3-5}\cmidrule(lr){6-8}
\textbf{Model} & \textbf{params} & \thead[r]{training\\loss$\downarrow$} & \thead[r]{$\Delta$loss vs.\\KDA (\%)} & \thead[r]{WikiText\\ppl$\downarrow$} & \thead[r]{LAMBADA\\ppl$\downarrow$} & \thead[r]{common-\\sense\\avg$\uparrow$} & \thead[r]{recall\\avg$\uparrow$} \\
\midrule
GDN2 & 1.59B & 2.0533 & 0.00 & 15.63 & 9.42 & 55.0 & 29.7 \\
KDA & 1.39B & 2.0533 & -- & 15.60\,$\pm$\,0.03 & 9.89\,$\pm$\,0.63 & 54.9\,$\pm$\,0.6 & 29.5\,$\pm$\,0.8 \\
\textbf{SDA ($G=8$, ours)} & 1.39B & 2.0545 & +0.06 & 15.57\,$\pm$\,0.06 & 9.53\,$\pm$\,0.30 & 54.4\,$\pm$\,0.8 & 29.2\,$\pm$\,0.3 \\
SDA ($G=1$) & 1.39B & 2.0606 & +0.36 & 15.75\,$\pm$\,0.08 & 10.26\,$\pm$\,0.57 & 54.4\,$\pm$\,0.5 & 29.7\,$\pm$\,0.5 \\
KDA + lower-bound & 1.39B & 2.0546 & +0.06 & 15.70\,$\pm$\,0.06 & 9.66\,$\pm$\,0.29 & 54.7\,$\pm$\,0.5 & 29.4\,$\pm$\,0.4 \\
\bottomrule
\end{tabular}}
\end{table}

\textbf{(b) 35B hybrid: in both 8k pretraining and 256k continued pretraining, the training loss and WikiText perplexity of SDA ($G=8$) are close to those of KDA.} Table~\ref{tab:hybrid-35b} reports the results of pretraining the two models for 100B tokens and of continued pretraining from those weights for 20B tokens with a 256k context. SDA ($G=8$) has a 0.50\% lower training loss than KDA in the 8k stage and a 0.47\% lower training loss in the 256k stage. WikiText perplexity is 9.69 for SDA ($G=8$) vs. 9.71 for KDA in the 8k stage, and 8.60 vs. 8.74 in the 256k stage. By contrast, in the 1.3B controlled experiment, SDA ($G=8$) has a 0.06\% higher training loss than KDA on average across seeds (\S\ref{sec:6.2}(a)). Because the 35B experiment has one seed per model, we cannot tell whether the differences between the two models on the primary metrics exceed seed variation. We therefore neither interpret the size of these differences nor rank the two models by the 35B primary metrics (\S\ref{sec:limitations}).

On the secondary metrics (LAMBADA perplexity, the nine commonsense benchmarks and the six recall benchmarks), SDA ($G=8$) is no worse than KDA in either stage. The differences are 0.28--0.31 on LAMBADA perplexity, 0.3--0.6 pp on the nine commonsense benchmarks and 0.7--0.8 pp on the six recall benchmarks. These differences are about the size of the standard deviation across seeds that we measured in the 1.3B controlled experiment at a different model scale (0.30--0.63 on LAMBADA perplexity, 0.5--0.8 pp on commonsense and 0.3--0.8 pp on recall). We therefore do not rank the two models by these secondary metrics either.

\textbf{On RULER, the model that scores higher depends on the context length.} After the 256k stage, both models have a RULER average of 32.7 at an evaluation length of 256k. KDA is 3.6 pp higher at 128k, whereas SDA ($G=8$) is 4.4 pp higher at 32k and 3.7 pp higher at 8k. For the models of the 8k stage, KDA is 5.1 pp higher at an evaluation length of 8k, and SDA ($G=8$) is 3.1 pp higher at 32k. Because we used only one question set and the 35B experiment has one seed per model, we do not rank the two models by these RULER differences either. We also do not compare the RULER scores in Table~\ref{tab:hybrid-35b} with values reported by other work, because we trained on only 20B tokens in the 256k stage.

\begin{table}[t]
\centering
\caption{Results of 8k pretraining (100B tokens) and 256k continued pretraining (20B tokens) of the 35B hybrid (\S\ref{sec:6.1}(ii)). In both stages, the training loss and WikiText perplexity of SDA ($G=8$) are close to those of KDA. With one seed per model, we do not rank the two models. The models are evaluated at the last checkpoint of each stage. Training loss is the average of the losses logged over the last steps of each stage (Appendix~\S\ref{sec:app-setup}), and the value in parentheses is the relative difference of this average from KDA (a negative value means a lower loss than KDA). Commonsense avg and recall avg cover the same benchmarks as in Table~\ref{tab:main-fromscratch}. RULER is the 13-task average (1 question set), and the models of the 8k stage are evaluated only at evaluation lengths of 8k and 32k.}
\label{tab:hybrid-35b}
\small
\setlength{\tabcolsep}{3pt}
\resizebox{\ifdim\width>\textwidth\textwidth\else\width\fi}{!}{\begin{tabular}{llrrrrrrrrr}
\toprule
 & & \multicolumn{2}{c}{\textbf{primary metrics}} & \multicolumn{7}{c}{\textbf{secondary metrics}} \\
\cmidrule(lr){3-4}\cmidrule(lr){5-11}
 & & & & & & & \multicolumn{4}{c}{\textbf{RULER$\uparrow$}} \\
\cmidrule(lr){8-11}
\textbf{Stage} & \textbf{Model} & \thead[r]{training\\loss$\downarrow$} & \thead[r]{WikiText\\ppl$\downarrow$} & \thead[r]{LAMBADA\\ppl$\downarrow$} & \thead[r]{common-\\sense\\avg$\uparrow$} & \thead[r]{recall\\avg$\uparrow$} & \textbf{256k} & \textbf{128k} & \textbf{32k} & \textbf{8k} \\
\midrule
8k & KDA & 1.7566 & 9.71 & 7.76 & 57.98 & 39.23 & -- & -- & 24.2 & 57.5 \\
 & \textbf{SDA ($G=8$, ours)} & 1.7478 ($-$0.50\%) & 9.69 & 7.45 & 58.25 & 39.96 & -- & -- & 27.3 & 52.4 \\
\midrule
256k & KDA & 1.5589 & 8.74 & 7.05 & 58.14 & 39.20 & 32.7 & 37.2 & 47.4 & 64.0 \\
 & \textbf{SDA ($G=8$, ours)} & 1.5516 ($-$0.47\%) & 8.60 & 6.77 & 58.73 & 39.98 & 32.7 & 33.6 & 51.8 & 67.7 \\
\bottomrule
\end{tabular}}
\end{table}

\subsection{Efficiency: kernel and training}
\label{sec:6.5}

\textbf{Kernel: for 8k forward+backward, FlashSDA is about 3$\times$ faster than the FLA KDA kernel and about 1.7$\times$ faster than the GQA kernel.} Table~\ref{tab:kernel-4way} reports the kernel runtimes of four kernels, all measured together on a single B200: the GQA kernel (FlashAttention-4~\citep{zadouri2026flashattention4}, FA4), the FLA KDA kernel, FlashKDA and FlashSDA. Each runtime is the mean of two \texttt{triton.testing.do\_bench} medians. For forward+backward at the 8k shapes (batch 12 and 24), FlashSDA is 3.31--3.32$\times$ faster than the FLA KDA kernel and 1.73--1.74$\times$ faster than the GQA kernel. At the 256k shapes, FlashSDA is 2.2--2.6$\times$ faster than the FLA KDA kernel for forward+backward, and at 1$\times$256k it is 30.7$\times$ faster than the GQA kernel. In the measurements for the table, one of the kernels that make up the backward pass of the FLA KDA kernel ran in FLA's TileLang implementation (\S\ref{sec:6.1}). With the TileLang backend switched off, the entire backward pass runs in the Triton implementation, as it did in 35B training. In this case, FlashSDA is 3.03$\times$ faster than the FLA KDA kernel for forward+backward on the two 8k shapes (Appendix~\S\ref{sec:app-setup}).

\textbf{Forward pass: FlashKDA is the fastest at 8k, and FlashSDA is the fastest at 256k.} In the forward pass, which corresponds to prefill, FlashSDA is 2.0--2.1$\times$ faster than the FLA KDA kernel at 8k and 1.7--1.9$\times$ faster at 256k. The public CUTLASS FlashKDA is 1.5$\times$ faster than FlashSDA in the 8k forward pass (at 12$\times$8k, 2.18 ms for FlashKDA vs. 3.25 ms for FlashSDA). At 256k the order reverses: FlashSDA is 1.75$\times$ faster than FlashKDA at 1$\times$256k and 1.05$\times$ faster at 2$\times$256k. In the 1$\times$256k rows, however, we applied sequence segmentation only to FlashSDA (\S\ref{sec:flashsda}). The FLA KDA kernel has its own intra-card context parallelism, a feature of the same kind as sequence segmentation. This feature covers only the forward pass, is off by default and did not run in our measurements.

\begin{table}[t]
\centering
\caption{Kernel runtimes in ms from the four-way kernel benchmark. For forward+backward at 8k, FlashSDA is about 3$\times$ faster than the FLA KDA kernel. Setup: B200, bf16, $H=24$, head dimension 128, $H_{kv}=4$ for GQA, and $G=8$ and $C=64$ for SDA; rows are batch $\times$ sequence length. KDA (FLA) is the FLA KDA kernel of \texttt{fla} 0.5.1, and the last column is the speedup of FlashSDA over it. FlashKDA is MoonshotAI's kernel, which assumes a decay lower bound and whose public repository provides only the forward pass. In the two 1$\times$256k rows, sequence segmentation is applied only to FlashSDA (\S\ref{sec:flashsda}). Bold marks the shortest time in each row. Appendix~\S\ref{sec:app-setup} reports the variation across repeated measurements and nodes, as well as the runtimes of the FLA KDA kernel with FLA's TileLang backend switched off.}
\label{tab:kernel-4way}
\small
\setlength{\tabcolsep}{4pt}
\resizebox{\ifdim\width>\textwidth\textwidth\else\width\fi}{!}{\begin{tabular}{lccccc}
\toprule
\textbf{shape $\cdot$ pass} & \textbf{GQA (FA4)} & \textbf{KDA (FLA)} & \textbf{FlashKDA} & \textbf{SDA (FlashSDA)} & \thead[c]{FlashSDA\\speedup over\\KDA (FLA)} \\
\midrule
12$\times$8k $\cdot$ fwd & 4.07 & 6.64 & \textbf{2.18} & 3.25 & 2.04$\times$ \\
12$\times$8k $\cdot$ fwd+bwd & 18.99 & 36.37 & n/a & \textbf{10.98} & 3.31$\times$ \\
24$\times$8k $\cdot$ fwd & 8.41 & 13.12 & \textbf{4.35} & 6.38 & 2.06$\times$ \\
24$\times$8k $\cdot$ fwd+bwd & 37.86 & 72.40 & n/a & \textbf{21.81} & 3.32$\times$ \\
1$\times$256k $\cdot$ fwd & 324.3 & 24.6 & 22.4 & \textbf{12.8} & 1.92$\times$ \\
1$\times$256k $\cdot$ fwd+bwd & 1,392.2 & 116.5 & n/a & \textbf{45.4} & 2.57$\times$ \\
2$\times$256k $\cdot$ fwd & 669.6 & 39.8 & 24.9 & \textbf{23.7} & 1.68$\times$ \\
2$\times$256k $\cdot$ fwd+bwd & 2,807.0 & 206.2 & n/a & \textbf{95.4} & 2.16$\times$ \\
\bottomrule
\end{tabular}}
\end{table}

\textbf{Training: in 8k pretraining, SDA ($G=8$) trained with FlashSDA reaches 1.33$\times$ the throughput of KDA and takes 24.3\% less wall-clock time than KDA for 100B tokens.} Table~\ref{tab:train-tps} reports, relative to KDA, the throughput, peak memory and wall-clock time of the two models of \S\ref{sec:6.2}(b) (same backbone, data, batch, optimizer and activation checkpointing). In 256k continued pretraining, SDA ($G=8$) reaches 1.27$\times$ the throughput of KDA and takes 18.8\% less wall-clock time for 20B tokens. The throughput ratio in training is smaller than the speedup in the kernel benchmark because a training step also includes computation outside the linear attention kernel. We measured the end-to-end wall-clock time, which includes checkpoint saving but not evaluation. Because the wall-clock time also includes time that does not enter the throughput average, such as the time to start training, the reduction in wall-clock time is smaller than the reduction computed from the throughput ratio.

\textbf{Training memory: SDA ($G=8$) uses 14\% less peak memory than KDA at 8k and 15\% less at 256k.} We interpret this difference as arising from two properties of FlashSDA: it keeps gate-related intermediate tensors with only token, head and group dimensions ($[T, H, G]$), and it does not materialize the cumulative decay at channel resolution.

\begin{table}[t]
\centering
\caption{Training throughput, peak memory and wall-clock time of the 35B hybrid relative to KDA trained with the FLA KDA kernel. SDA ($G=8$) trained with FlashSDA takes 24.3\% less wall-clock time than KDA in 8k pretraining and 18.8\% less in 256k continued pretraining. Setup: 64 B200 GPUs (8 nodes), bf16, full activation checkpointing, same global batch. Wall-clock time covers the whole of each stage (including checkpoint saving, excluding evaluation). Appendix~\S\ref{sec:app-setup} gives the steps over which throughput is averaged.}
\label{tab:train-tps}
\small
\setlength{\tabcolsep}{4pt}
\resizebox{\ifdim\width>\textwidth\textwidth\else\width\fi}{!}{\begin{tabular}{llrrrrrr}
\toprule
 & & \multicolumn{3}{c}{\textbf{8k pretraining}} & \multicolumn{3}{c}{\textbf{256k continued pretraining}} \\
\cmidrule(lr){3-5}\cmidrule(lr){6-8}
\textbf{Model} & \textbf{Kernel} & \textbf{throughput} & \thead[r]{peak\\mem} & \thead[r]{wall-clock\\time} & \textbf{throughput} & \thead[r]{peak\\mem} & \thead[r]{wall-clock\\time} \\
\midrule
KDA & FLA & 1.00$\times$ & baseline & baseline & 1.00$\times$ & baseline & baseline \\
\textbf{SDA ($G=8$, ours)} & FlashSDA & 1.33$\times$ & $-$14\% & $-$24.3\% & 1.27$\times$ & $-$15\% & $-$18.8\% \\
\bottomrule
\end{tabular}}
\end{table}

\section{Related work}
\label{sec:related}

\textbf{The linear attention lineage and decay resolution.} SDA belongs to the lineage that runs from additive linear attention~\citep{katharopoulos2020transformers} to KDA (\S\ref{sec:background}). Within this lineage, SDA lowers the decay resolution to the group level and keeps $q/k/v$, the state and $\beta$ the same as in KDA. Mamba-2~\citep{dao2024transformers} and GDN~\citep{yang2025gateddelta} use head-wise scalar decay, and GLA~\citep{yang2024gated} and KDA~\citep{kimiteam2025kimilinear} use channel-wise decay. On the decay resolution axis, SDA lies between GDN ($G=1$) and KDA ($G=d_k$) (Table~\ref{tab:lineage}). GDN2~\citep{hatamizadeh2026gdn2} and FG$^2$-GDN~\citep{sun2026fg2gdn} raised the resolution of the editing axis (erase and write gates, $\beta$) to the channel level. The editing axis is orthogonal to the forgetting axis, on which SDA changes the resolution.

\textbf{Grouping in GQA and SDA.} The grouping in SDA uses the same sharing scheme as GQA~\citep{ainslie2023gqa}, but it differs in the axis that is grouped and in its purpose. GQA keeps one set of K/V per group of query heads, which reduces the size of the KV cache. SDA places one decay gate on each group of key channels in a head, so that the GEMM output can be multiplied by the decay factor (\S\ref{sec:3.2}).

\textbf{Prior work comparing decay resolutions.} \citet{qin2025elucidating} experimentally compared head-wise scalar decay and channel-wise decay, which differ in decay resolution (decay granularity). They reported that, under the same decay parameterization, channel-wise decay consistently gives higher language modeling quality than head-wise scalar decay. In our 1.3B controlled experiment, training loss is lowest for KDA, next lowest for SDA ($G=8$) and highest for SDA ($G=1$) (\S\ref{sec:6.2}(a)). This order is consistent with their report. As the condition for preserving the relative-position property of RoPE, the same study~\citep[Appendix~A.3]{qin2025elucidating} assumed a decay form of intermediate resolution in which each pair of adjacent channels shares one decay value. The study did not train models in that form.

\textbf{Concurrent work on intermediate resolution.} Systolic Linear Attention~\citep{amirkhanyan2026systolic}, a concurrent work, trained and compared models with a decay gate of intermediate resolution between GDN and KDA. Systolic Linear Attention partitions 256 key channels into four groups of 64 and places one scalar decay on each group.\footnote{GDN2 also forms groups, but it groups value heads along the head axis, as in GQA. The value heads in each group share one set of $q$, $k$ and log-decay. The decay resolution within each head remains channel-wise ($d_k$ channels)~\citep[\S3.5]{hatamizadeh2026gdn2}.} That work reported that the model with four groups ($G=4$) has lower perplexity than the model with $G=1$. It also reported that, averaged over two seeds, the perplexity of the $G=4$ model is within 0.055 of the perplexity of a model with the same configuration but channel-wise decay. Our results (\S\ref{sec:6.2}) agree with the reported finding that the perplexity difference from channel-wise decay is small at an intermediate resolution. However, Systolic Linear Attention and SDA differ in their target hardware and in how much of KDA they change. Systolic Linear Attention targets TPUs. In addition to placing one decay gate on each group, it increases the number of key channels to 256 and shares the queries, keys and $\beta$ across several value heads. SDA targets Blackwell GPUs and changes only the resolution of the decay gate in KDA.

\textbf{Approaches to the GEMM constraint of channel-wise decay.} Kimi K3~\citep{kimiteam2026kimik3} used a decay lower bound to avoid the overflow that can arise when channel-wise decay is folded (\S\ref{sec:3.2}). GLA~\citep[\S4.3]{yang2024gated} and Kimi Linear~\citep{kimiteam2025kimilinear} used secondary chunking to avoid the same overflow (\S\ref{sec:2.1}). HGRN~\citep{qin2023hgrn} and HGRN2~\citep{qin2024hgrn2} used a lower bound on a decay gate earlier than K3, in their forget gate. Erase-then-Delta Attention~\citep{li2026eda} also uses the same log-decay lower bound of $-5$ as K3. A lower bound changes the range of the decay values, and secondary chunking changes the tile structure. Both keep the channel-wise resolution, whereas SDA changes the resolution. For scalar decay, the state space duality algorithm~\citep{dao2024transformers} and the GDN kernel~\citep{yang2025gateddelta} already use post-scale, which multiplies the output tile by the decay factor after the GEMM (\S\ref{sec:3.2}). SDA and Systolic Linear Attention both extend the scope of post-scale from scalar decay ($G=1$) to group-wise decay. Like SDA and Systolic Linear Attention, Triadic Linear Attention~\citep{sieberling2026triadic}, which uses a third-order state, has several decays and avoids overflow without a lower bound. It places one scalar decay on each slice of the state and computes the decay factor directly from the difference of cumulative log-decays.

\textbf{A kernel that keeps the channel-wise resolution.} FlashKDA~\citep{moonshot2026flashkda}, MoonshotAI's CUTLASS kernel, keeps the channel-wise resolution, and its public repository provides only the forward pass. FlashKDA assumes a decay lower bound. With a chunk size of 16 (the length of a sub-chunk in \S\ref{sec:2.1}) and a log-decay lower bound of $-5$, it keeps the fold factors of the cumulative decay within the bf16 range and, like K3, computes with fold. Unlike FlashKDA, FlashSDA implements and releases both the forward and the backward pass of the chunkwise computation for a grouped decay gate with no lower bound (\S\ref{sec:flashsda}).

\textbf{Starting point of FlashSDA and kernels for comparison.} FlashQLA~\citep{qwenteam2026flashqla}, from which FlashSDA started, is QwenLM's GDN kernel written in TileLang (\S\ref{sec:flashsda}). FLA~\citep{yang2024fla} is the reference implementation of chunkwise linear attention kernels. We benchmark FlashSDA against the FLA KDA kernel, FlashKDA and FlashAttention-4~\citep{zadouri2026flashattention4} (\S\ref{sec:6.5}). We did not measure the Blackwell KDA engines of the NVIDIA cuDNN frontend~\citep{nvidia2026cudnnfrontend} or the linear attention kernels of FlashInfer~\citep{ye2025flashinfer} in the same environment.

\textbf{Broader linear attention and hybrid models.} Several models outside the lineage in Table~\ref{tab:lineage} also compress context into a fixed-size state. Examples include Mamba~\citep{gu2024mamba}, RetNet~\citep{sun2023retentive}, RWKV~\citep{peng2024eagle}, xLSTM~\citep{beck2024xlstm} and models of the test-time training family~\citep{sun2024ttt}. Jamba~\citep{lieber2024jamba}, MiniMax-01~\citep{minimax2025minimax01} and Nemotron-H~\citep{nvidia2025nemotronh} are large-scale hybrid models that mix state space model or linear attention layers with softmax attention layers. We do not propose a new hybrid configuration, and our 35B experiment uses the backbone of \S\ref{sec:6.1}(ii).

\section{Limitations}
\label{sec:limitations}

We note four limitations, concerning the statistical scope of the quality comparison, the attribution of the speedup, the measurement hardware and the conditions of the lower-bound model.

\begin{enumerate}[leftmargin=*]
\item \textbf{Statistical scope and scale dependence.} In the 35B experiment, we compared the models in only one setup (\S\ref{sec:6.1}(ii)), so the size of the differences between models may change in setups with another linear attention parameterization or learning rate. We compared only three values of $G$ at 1.3B ($G=1$, $G=8$ and $G=d_k$, i.e., KDA) and two at 35B ($G=8$ and $G=d_k$), and we tested only one hybrid ratio, softmax:linear = 1:3. Because we trained the 35B models on only 100B tokens with an 8k context and 20B tokens with a 256k context, we could not confirm how the differences between models change with longer training. The 35B experiment has one seed per model, and we measured seed variation only with the three seeds per model of the 1.3B controlled experiment. SDA ($G=8$) has a 0.04--0.09\% higher training loss than KDA in the three seeds at 1.3B and a 0.5\% lower one at 35B (\S\ref{sec:6.2}). We could not determine whether this difference in sign comes from the different conditions of the two experiments (model scale, architecture and training configuration) or from training variation. We evaluated the 35B models on RULER with only one question set, so we do not rank the two models by the differences in RULER scores.
\item \textbf{Attribution of the speedup.} Grouping makes it possible to build a kernel that carries out the entire pairwise computation within a chunk with GEMM and without a lower bound (\S\ref{sec:3.2}). FlashSDA is such a kernel, and the FLA KDA kernel is not. However, we did not measure how much this structural difference contributes to speed. The speedup of FlashSDA over the FLA KDA kernel (about 3$\times$ for forward+backward on 8k-token sequences, Table~\ref{tab:kernel-4way}) is measured between two kernels that differ in both decay resolution and level of kernel optimization. Even between two GDN (head-wise scalar decay) kernels that differ only in implementation, the Blackwell forward kernel of FlashInfer~\citep{ye2025flashinfer} is reported to be about 2.5--3.0$\times$ faster than the Triton kernel of \texttt{fla} 0.4.2 at 1$\times$8k on a B200.\footnote{These are the B200 values reported in PR \#3001 of the FlashInfer repository (April 2026, github.com/\allowbreak flashinfer-ai/\allowbreak flashinfer/\allowbreak pull/\allowbreak 3001): 3.01$\times$ with $h_v=64$ value heads and 2.51$\times$ with $h_v=48$. We did not measure them ourselves.} We measured FlashQLA, the GDN kernel (head-wise scalar decay) from which FlashSDA started, on the same B200 as FlashSDA and at the same shapes as in Table~\ref{tab:kernel-4way} (12$\times$8k and 24$\times$8k). For forward+backward at 8k, FlashQLA is about 2$\times$ faster than FlashSDA. This gap from a head-wise scalar decay kernel combines the cost of the per-group post-scale and the group sum with the implementation differences between the two kernels, so it does not isolate the cost of grouping. The contribution of grouping to the speedup can be estimated by measuring, on the same B200 and at the same shapes, the forward+backward runtime of a channel-wise decay kernel that has no lower bound and is optimized to the same level as FlashSDA.
\item \textbf{Measurement hardware.} We measured speed only on B200 GPUs. The choice of group size also depends on the hardware. We matched the group size to 16, the reduction width of the dense bf16 MMA instruction of Blackwell, so the highest decay resolution at which GEMM can be computed without padding is specific to this reduction width (\S\ref{sec:3.3}).
\item \textbf{Conditions of the lower-bound model.} We trained the lower-bound model, which has a decay lower bound, only at the 1.3B scale, with one initialization and one value of the lower bound. This model also differs from KDA in the form of its gate function and in the initialization of $A_h$, and we did not isolate the effect of the lower bound itself from these differences (Appendix~\S\ref{sec:app-lb}).
\end{enumerate}

\section{Conclusion}
\label{sec:conclusion}

Head-wise scalar decay has one decay gate per head, so GEMM computes the dot product of query and key first, and the decay is applied separately to the GEMM output (post-scale). Because a decay that differs across channels cannot be applied separately in this way, existing methods that keep the channel-wise resolution split the decay into two factors and multiply them into the query and the key in advance. To avoid the overflow that can then arise, they either compute the terms within a sub-chunk elementwise or place a lower bound on the decay. With elementwise computation, the result is exact without a lower bound, but tensor core GEMM cannot be used for the terms within a sub-chunk. A decay lower bound, which limits how much the state can decay in one step, allows those terms to be computed with GEMM as well. Instead of placing a lower bound, SDA lowers the resolution: with one decay gate per channel group, it extends the scope of post-scale from head-wise scalar decay to group-wise decay. As a result, SDA carries out the entire pairwise computation within a chunk with GEMM and without a lower bound, in a chunkwise form algebraically equivalent to the SDA recurrence (\S\ref{sec:3.2}). We match the group size to the reduction width of the dense bf16 MMA instruction of Blackwell, and the resulting number of groups is the highest decay resolution at which GEMM can be computed with this MMA instruction without padding (\S\ref{sec:3.3}).

Although the number of decay gates per head drops from 128 in KDA (one per channel) to 8 in SDA (one per group), SDA stays close to KDA in quality. In the 1.3B controlled experiment, SDA ($G=8$) has a higher training loss than KDA in all three seeds, but the difference is within 0.1\%. In the 35B hybrid, the training loss and WikiText perplexity of SDA ($G=8$) are close to those of KDA in both 8k pretraining and 256k continued pretraining. On RULER, a secondary metric, the model that scores higher depends on the context length (\S\ref{sec:6.2}). Because the 35B experiment has one seed per model, we cannot tell whether the differences between the two models exceed seed variation. We therefore neither interpret the size of these differences nor rank the two models by the 35B results (\S\ref{sec:limitations}).

For forward+backward on 8k-token sequences, FlashSDA is about 3$\times$ faster than the FLA KDA kernel. In 8k pretraining (100B tokens) of the 35B hybrid, SDA ($G=8$) trained with FlashSDA takes 24.3\% less end-to-end wall-clock time than KDA with the FLA KDA kernel (\S\ref{sec:6.5}). Both the speedup of about 3$\times$ and the 24.3\% reduction are relative to this kernel, a reference implementation. We did not compare against a channel-wise decay kernel that has no lower bound and is optimized to the same level as FlashSDA, so we do not interpret the whole speedup of about 3$\times$ as the contribution of grouping. In the forward pass, FlashKDA, a channel-wise decay kernel that assumes a decay lower bound, is faster than FlashSDA at 8k, and FlashSDA is faster at 256k (\S\ref{sec:6.5}).

Three questions remain. The first is how the training loss difference between SDA ($G=8$) and KDA changes at 35B with other seeds, at larger scales and with contexts longer than 256k (\S\ref{sec:6.2}). The second is whether raising the decay resolution to $G>8$, which requires padding or a redesign of the current kernel, reduces the difference from KDA on the primary metrics (\S\ref{sec:3.3}). The third is what share of the speedup of about 3$\times$ comes from grouping (\S\ref{sec:limitations}).

\bibliographystyle{plainnat}
\bibliography{references}

\appendix
\section{Chunkwise form of KDA and the terms that change in SDA}
\label{sec:equations}

In the main text, \S\ref{sec:2.1} shows only the entrywise expression in Eq.~\eqref{eq:entry}, the part of the chunkwise form of KDA where the overflow problem arises. This section explains the two steps that lead from the per-step form in Eq.~\eqref{eq:kda} to the chunkwise form and then presents the full chunkwise form of Kimi Linear~\citep[Eq.~6--9]{kimiteam2025kimilinear} in the notation of \S\ref{sec:2.1}. We stack $q_r$, $k_r$, $v_r$ and $o_r$ ($r=1,\dots,C$) of a chunk as the rows of the matrices $Q$, $K$, $V$ and $O$, and we collect $\beta_r$ into the vector $\boldsymbol{\beta}$. The state entering the $t$-th chunk is $S_{[t]}$, and the state passed to the next chunk is $S_{[t+1]}$ ($S$ and $S'$ in Algorithm~\ref{alg:sda-fwd}). The vector $\boldsymbol{\gamma}_r = e^{\bar g_r}$ is the cumulative decay up to token $r$ and is the $r$-th row of $\boldsymbol{\Gamma}^{1\to C}$. The matrix $\boldsymbol{\Gamma}^{r \to C}$ has size $C \times d_k$, and its row $r$ is $e^{\bar g_C - \bar g_r}$ (the cumulative decay from just after token $r$ to the chunk end). The vector $\boldsymbol{\gamma}_C = e^{\bar g_C}$ is the cumulative decay over the whole chunk.

\textbf{Two steps from the per-step form to the chunkwise form.} (A) We absorb the channel-wise decay into the keys by conjugation, using the identity $\mathrm{Diag}(\boldsymbol{\gamma}_r^{-1})(I-\beta_r k_r k_r^\top)\mathrm{Diag}(\boldsymbol{\gamma}_r) = I - \beta_r(\boldsymbol{\gamma}_r^{-1}\odot k_r)(\boldsymbol{\gamma}_r \odot k_r)^\top$. On the right-hand side of this identity, the key appears in two factors, one multiplied by the reciprocal of the cumulative decay and the other by the cumulative decay. The two factors are $K/\boldsymbol{\Gamma}^{1\to C}$ and $\boldsymbol{\Gamma}^{1\to C}\odot K$ in Eqs.~\eqref{eq:ut} and \eqref{eq:out}. The overflow problem of \S\ref{sec:2.1} arises in the factor multiplied by the reciprocal. (B) We unroll the $C$ erase+write operations within a chunk with the WY representation~\citep{bischof1987wy} and compress them with the UT transform~\citep{joffrain2006accumulating}. Step (B) gives $M$ in Eq.~\eqref{eq:ut} and $W, U$ in Eq.~\eqref{eq:wu}. For the detailed derivation, see~\citet{kimiteam2025kimilinear} and~\citet{yang2024parallelizing}. The two steps give the following chunkwise form.

\begin{equation}
\label{eq:ut}
A_{kk} = \mathrm{StrictTril}\!\left(\mathrm{Diag}(\boldsymbol{\beta})\left(\boldsymbol{\Gamma}^{1 \to C} \odot K\right)\left(K/\boldsymbol{\Gamma}^{1 \to C}\right)^{\!\top} \right),\qquad M = (I + A_{kk})^{-1}\,\mathrm{Diag}(\boldsymbol{\beta})
\end{equation}

\begin{equation}
\label{eq:wu}
W = M \left(\boldsymbol{\Gamma}^{1 \to C} \odot K\right),\qquad U = MV,\qquad S_{[t+1]} = \mathrm{Diag}(\boldsymbol{\gamma}_C)\, S_{[t]} + \left(\boldsymbol{\Gamma}^{r \to C} \odot K\right)^{\!\top}\left(U - W S_{[t]}\right)
\end{equation}

\begin{align}
\label{eq:out}
O &= A_{qk}\left(U - W S_{[t]}\right) + \left(\boldsymbol{\Gamma}^{1 \to C} \odot Q\right) S_{[t]},\\
A_{qk} &= \mathrm{Tril}\!\left(\left(\boldsymbol{\Gamma}^{1 \to C} \odot Q\right)\left(K/\boldsymbol{\Gamma}^{1 \to C}\right)^{\!\top}\right)
\end{align}

Writing out the $[i,j]$ entry of $A_{qk}$ in Eq.~\eqref{eq:out} gives Eq.~\eqref{eq:entry} (\S\ref{sec:2.1}). The matrix $A_{kk}$ in Eq.~\eqref{eq:ut} has the form of Eq.~\eqref{eq:entry} with $k$ in place of $q$ and with the row scaling $\beta_i$, and it keeps only the entries with $i > j$.

\textbf{Terms that change in SDA.} Only $A_{kk}$ in Eq.~\eqref{eq:ut} and $A_{qk}$ in Eq.~\eqref{eq:out} change form. We build these two terms with the per-group partial GEMMs and post-scale of Eq.~\eqref{eq:postscale} instead of the $K/\boldsymbol{\Gamma}$ fold. The remaining equations, including $W$, $U$ and the state update in Eq.~\eqref{eq:wu}, keep their form. In these equations, the matrices $\boldsymbol{\Gamma}^{1\to C}$ and $\boldsymbol{\Gamma}^{r\to C}$ and the vector $\boldsymbol{\gamma}_C$ are obtained by broadcasting each group value to the channels of its group.

\textbf{An identity separates the triangular solve from the decay under head-wise scalar decay but does not hold in general for the group sum.} Let $D[i,j]=e^{\bar g_i-\bar g_j}$ be the $C\times C$ pairwise decay matrix of head-wise scalar decay. Let $T = \mathrm{StrictTril}(\mathrm{Diag}(\boldsymbol{\beta})KK^\top)$ be the raw pairwise matrix before the decay is multiplied in. Let $T^{(m)}$ be the matrix of the same form built from the channels of group $m$ alone, and let $D^{(m)}$ be the pairwise decay matrix of group $m$ (line 4 of Algorithm~\ref{alg:sda-fwd}). With head-wise scalar decay, setting $s_i = e^{\bar g_i}$ gives $D \odot T = \mathrm{Diag}(s)\,T\,\mathrm{Diag}(s)^{-1}$, a similarity transform of $T$. The similarity transform gives the identity $(I + D \odot T)^{-1} = D \odot (I+T)^{-1}$, which separates the triangular solve from the decay, and FlashQLA~\citep{qwenteam2026flashqla} uses this separation. In the group sum $\sum_m D^{(m)} \odot T^{(m)}$, each term has the cumulative decay of its own group in place of $s$. When the pairwise decay $D^{(m)}$ differs across groups, the identity does not hold, because this sum cannot in general be written in the form $\mathrm{Diag}(s)\,T\,\mathrm{Diag}(s)^{-1}$ (with $T=\sum_m T^{(m)}$) for any $s$. Algorithm~\ref{alg:sda-fwd} therefore applies forward substitution directly to the matrix obtained after the group sum (line 8).

\section{Experimental setup and implementation details}
\label{sec:supplementary}

\subsection{Details of the experimental setup}
\label{sec:app-setup}

\textbf{1.3B.} We used a 100B-token sample of FineWeb-Edu and the 32k-vocabulary tokenizer released by FLA. We trained on 100B tokens over a total of 23,842 steps. We used AdamW with weight decay 0.1, and after a warmup over 1B tokens (238 steps) the learning rate decreased on a cosine schedule to 0.1$\times$ the maximum. We clipped gradients at 1.0, used a short conv kernel size of 4, and trained on packed variable-length sequences with a 4k context. All models used $64 \times 65{,}536 = 4{,}194{,}304$ tokens per optimizer step (number of GPUs $\times$ tokens per GPU), 8$\times$ the GDN2 paper's setting of 0.5M, so we reselected the learning rate with a short sweep on the KDA 1.3B model. In the sweep, the cosine schedule finished within 3,000 steps, and the final loss at step 3,000 was 2.465 at learning rate $4\times10^{-4}$, 2.321 at $10^{-3}$, 2.272 at $2.5\times10^{-3}$ and 2.360 at $5\times10^{-3}$. We therefore chose $2.5\times10^{-3}$, which gave the lowest loss.

No 1.3B model uses the negative-eigenvalue extension. KDA, SDA ($G=8$) and SDA ($G=1$) all use the gate initialization $A_h \sim \log U(1,16)$, and the gate bias $\delta$ (the \texttt{dt} bias of \texttt{fla}) uses inverse-softplus initialization. In the seed-42 1.3B runs of KDA, SDA ($G=8$) and the lower-bound model, one of the kernels that make up the backward pass of the FLA KDA kernel (\S\ref{sec:6.1}(i), \S\ref{sec:app-lb}) ran in the Triton implementation. In the remaining runs of the KDA, SDA ($G=8$), SDA ($G=1$) and lower-bound models (all seed-43 and seed-44 runs, and the seed-42 run of SDA with $G=1$), the same backward kernel ran in FLA's TileLang implementation. KDA and SDA ($G=8$) with the same seed therefore used the same backward implementation. GDN2 has more parameters than KDA (1.59B vs. 1.39B), since the erase and write gates of GDN2 are full-rank, as in its official implementation. Because of activation memory, in GDN2 training we reduced the tokens per GPU in each forward pass from 65,536 to 32,768 and used 2 gradient accumulation steps to keep the same number of tokens per step. The context length of 4k is the same as for the other models.

\begin{table}[t]
\centering
\caption{Per-seed $\Delta$loss and WikiText perplexity in the 1.3B controlled experiment (\S\ref{sec:6.2}(a)). The models and metrics are defined as in Table~\ref{tab:main-fromscratch}, except that $\Delta$loss here is the per-seed value relative to the KDA run of the same seed.}
\label{tab:app-seeds}
\small
\begin{tabular}{lrrrrrr}
\toprule
 & \multicolumn{3}{c}{\textbf{$\Delta$loss vs. KDA (\%)}} & \multicolumn{3}{c}{\textbf{WikiText ppl$\downarrow$}} \\
\cmidrule(lr){2-4}\cmidrule(lr){5-7}
\textbf{Model} & \textbf{seed 42} & \textbf{seed 43} & \textbf{seed 44} & \textbf{seed 42} & \textbf{seed 43} & \textbf{seed 44} \\
\midrule
KDA & -- & -- & -- & 15.63 & 15.59 & 15.58 \\
\textbf{SDA ($G=8$, ours)} & +0.04 & +0.04 & +0.09 & 15.62 & 15.50 & 15.60 \\
SDA ($G=1$) & +0.34 & +0.37 & +0.36 & 15.66 & 15.80 & 15.79 \\
KDA + lower-bound & +0.05 & +0.06 & +0.08 & 15.74 & 15.73 & 15.64 \\
\bottomrule
\end{tabular}
\end{table}

\textbf{35B hybrid.} We trained on 64 B200 GPUs (8 nodes) in bf16. The softmax attention layers use GQA with 24 query heads and 4 key-value heads. The linear attention layers have 24 heads, and their head dimension is $d_k=d_v=128$. The two models, KDA and SDA ($G=8$), have the same configuration for the $q/k/v$ computation (short conv + Swish, L2 normalization of $q/k$), the low-rank projection of the decay gate, head-wise RMSNorm and the sigmoid output gate. Neither uses the negative-eigenvalue extension, both have an output gate bias, and both use the same gate initialization as the 1.3B models. The tokenizer is the same 32k-vocabulary tokenizer as for the 1.3B models.

We optimized the projection matrices of the softmax attention layers with Muon~\citep{jordan2024muon} and the remaining parameters with AdamW ($\beta_1=0.9$, $\beta_2=0.95$). For both optimizers, we used a maximum learning rate of $10^{-3}$ and a weight decay of 0.1, except that we applied no weight decay to $A_h$ and the gate bias $\delta$ of the decay gate. We clipped gradients at 1.0.

For 8k pretraining, we packed the 100B-token sample of FineWeb-Edu into sequences of length 8,192 and trained for 5,960 steps with 32 sequences per GPU, at 16.8M tokens per step. After a warmup of 60 steps, the learning rate decreased on a cosine schedule to 0.1$\times$ the maximum. For 256k continued pretraining, we packed 11 text subsets of ProLong (including code repositories, books, textbooks, arXiv papers and web documents) into sequences of length 262,144. A document longer than a sequence is split at the sequence boundary and continues in the next sequence. We trained for 1,200 steps (20B tokens) on 64 GPUs with one sequence per GPU. We reset the optimizer state. In every parameter group, we set the maximum learning rate of the 256k stage to 0.1$\times$ the maximum of the 8k stage. After a warmup of 20 steps, the learning rate decreased on a sqrt schedule to 0.25$\times$ the maximum learning rate of the 256k stage.

In the 256k stage, the 10 softmax attention layers use block-wise sparse attention. For each query token, we score the 128-token blocks with a sample of the keys taken at a stride of 4 tokens. We normalize the scores with a softmax in each head and then sum them across heads, so all heads select the same blocks. We compute attention only over the 32 highest-scoring blocks and the first 256 tokens of the sequence.

We evaluated the 35B models with the last checkpoint of each stage (step 5,959 for KDA and step 5,960 for SDA in the 8k stage, and step 1,200 for both models in the 256k stage). For each stage, the training loss in Table~\ref{tab:hybrid-35b} is the average of the losses logged every 10 steps over the last steps of that stage (500 steps for the 8k stage and 200 steps for the 256k stage). The throughput in Table~\ref{tab:train-tps} is likewise a per-stage average, taken over the values logged at steps 1,000--5,960 of the 8k stage and at steps 200--1,200 of the 256k stage.

\textbf{Evaluation benchmarks.} The commonsense evaluation consists of nine benchmarks: PIQA~\citep{bisk2020piqa}, HellaSwag~\citep{zellers2019hellaswag}, WinoGrande~\citep{sakaguchi2019winogrande}, ARC-e and ARC-c~\citep{clark2018arc}, OpenBookQA~\citep{mihaylov2018openbookqa}, SIQA~\citep{sap2019socialiqa}, BoolQ~\citep{clark2019boolq} and LAMBADA (accuracy). The choice of these benchmarks and the HellaSwag metric (acc\_norm) follow the GDN2 paper~\citep[Table~2]{hatamizadeh2026gdn2}.

\textbf{Kernel benchmark.} For GQA in Table~\ref{tab:kernel-4way}, we used the FA4 backend~\citep{zadouri2026flashattention4} of FlexAttention~\citep{dong2024flexattention}. We measured the four kernels (the GQA kernel, the FLA KDA kernel, FlashKDA and FlashSDA) in one session on a single B200, each kernel in its own process, with PyTorch 2.13.0, Triton 3.7.1 and TileLang 0.1.11. We used \texttt{fla} 0.5.1 as distributed on PyPI for the FLA KDA kernel, FA4 4.0.0b19 for GQA, and FlashKDA from its public repository at the commit of November 15, 2026. We excluded projection, conv, norm and MoE from the measurements. We measured each shape twice, and each value in the table is the mean of the two medians from \texttt{triton.testing.do\_bench}.

\textbf{Variation across repeated measurements and nodes.} The two measurements of a shape differ by at most 0.8\% for the FLA KDA kernel, FlashKDA and FlashSDA, and by at most 7\% for the GQA kernel. In a further measurement at the end of the session, the runtimes of the FLA KDA kernel and FlashSDA differ from the table values by at most 0.4\%. We also repeated the same measurements on a second node, where the runtimes of the FLA KDA kernel, FlashKDA and FlashSDA differ from the table values by at most 0.3\%, and the runtimes of the GQA kernel by at most 2.6\%.

\textbf{Backward implementation of the FLA KDA kernel.} The backward implementation of the FLA KDA kernel depends on the backend setting of FLA and on whether TileLang can be used. In the measurements for Table~\ref{tab:kernel-4way}, one of the kernels that make up the backward pass ran in FLA's TileLang implementation. In the same session, we also measured the FLA KDA kernel with the TileLang backend switched off. The entire backward pass then ran in the Triton implementation, as it did in 35B training. With the TileLang backend switched off, the forward+backward runtimes of the FLA KDA kernel on the two 8k shapes are 33.26 ms and 66.16 ms, about 9\% shorter than the table values. FlashSDA does not use FLA's backend, so its runtimes are the same as in the table. It is 3.03$\times$ faster than the FLA KDA kernel with the TileLang backend switched off, compared with 3.31--3.32$\times$ in the table. At 1$\times$256k, the forward+backward runtime of the FLA KDA kernel with the TileLang backend switched off is 107.9 ms, about 7\% shorter than the table value, and FlashSDA is 2.38$\times$ faster than this kernel.

\subsection{The lower-bound model}
\label{sec:app-lb}

The lower-bound model is a reference model that replaces the decay gate function of KDA with the sigmoid form defined in the public Kimi K3 code (\S\ref{sec:3.2}). We used only one value of the log-decay lower bound, $g_{\min}=-5$. We trained this model only in the 1.3B controlled experiment. We used the settings and seeds of KDA, SDA ($G=8$) and SDA ($G=1$) in Table~\ref{tab:main-fromscratch}, and we used the \texttt{safe\_gate} option of the FLA KDA kernel. However, FLA uses a different default initialization of $A_h$ for each gate function: $\log U(1,16)$ for the softplus form of KDA and SDA, and 0 for the sigmoid form. The default for the sigmoid form is the initialization stated in the Kimi K3 report~\citep[\S2.1.1]{kimiteam2026kimik3}. Because each model used the default of its own gate function, $A_h$ starts at 0 for the lower-bound model and at $\log U(1,16)$ for the other three models (KDA, SDA ($G=8$) and SDA ($G=1$)). The lower-bound row of Table~\ref{tab:main-fromscratch} was therefore obtained with this initialization and this value of the lower bound, and it does not isolate the effect of the lower bound itself.

\subsection{Numerical equivalence of the kernels and the serving path}
\label{sec:app-serving}

The quality comparison in \S\ref{sec:6.2}(b) assumes that FlashSDA, the FLA KDA kernel and SGLang serving compute the same function (\S\ref{sec:6.1}(ii)). This section checks the numerical equivalence among the training-code kernels, the HF implementation (the Hugging Face transformers implementation) and the serving engines (vLLM and SGLang), and between FlashSDA with sequence segmentation on and off. Of these checks, the direct kernel comparison and the comparison between the training code and SGLang serving test the assumption of the quality comparison. On the two models of \S\ref{sec:6.1}(ii), we compared only the mean NLL between the training code and SGLang serving. For the other checks that need a trained model, we used the weights of KDA and SDA ($G=8$) models that have the same 35B hybrid backbone as in \S\ref{sec:6.1}(ii) but were trained with different data and a different setup. The checks in this section show numerical equivalence only and are not evidence of architecture quality.

\textbf{Direct kernel comparison.} Within the same training code, we directly compared FlashSDA with the FLA KDA kernel on the NLL of the forward pass and on the gradient of one layer. For the NLL comparison, we used the weights of the SDA ($G=8$) model above, which was trained up to a 256k context with different data and a different setup. Keeping these weights fixed and changing only the kernel, we computed the NLL of held-out documents of length 64k. The mean NLL difference between the two kernels is $7\times10^{-5}$, the mean absolute per-token NLL difference ($|\Delta|$) is 0.03, and the mean NLL difference per position bin is at most $5\times10^{-4}$. For the gradient comparison, we used one randomly initialized SDA layer in each of the 1.3B and 35B configurations and also compared the output. The input was a random sequence of length 8k (8,192 tokens) split into 4 documents. We ran the two kernels in bf16 and measured their relative errors against the fp32 FLA implementation. In the 1.3B configuration, the relative error of the output is $9.0\times10^{-3}$ for the FLA KDA kernel and $9.1\times10^{-3}$ for FlashSDA. For the input gradient, it is $1.7\times10^{-2}$ for the FLA KDA kernel and $1.6\times10^{-2}$ for FlashSDA. The parameter gradients also have relative errors of the same order of magnitude for the two kernels. In the 35B configuration, the relative error of the output is $9.0\times10^{-3}$ for both kernels, and the relative error of the input gradient is $1.7\times10^{-2}$ for the FLA KDA kernel and $1.6\times10^{-2}$ for FlashSDA.

\textbf{Sequence segmentation.} To check whether sequence segmentation links the states at the segment boundaries without approximation (\S\ref{sec:flashsda}), we compared the results with segmentation on and off for random inputs of length 256k (batch 1, 24 heads). We used three settings that differ in the strength of the decay, and in all three, both the forward and the backward pass were split into 64 segments. In the setting with the weakest decay, the median cumulative log-decay over one segment (4,096 tokens) is $-1.5$, so the boundary state and its gradient propagate across several segments. In the setting with the strongest decay (median cumulative log-decay over one segment about $-7{,}400$), a state that crosses a segment boundary decays to 0 before it reaches the next boundary, so the gradients with segmentation on and off coincide. Across the three settings, the relative L2 difference is at most $4.4\times10^{-3}$ for the output and at most $6.0\times10^{-3}$ for the gradients of the inputs, gates and parameters. In the two settings that take an initial state as input, the difference is at most $3.6\times10^{-3}$ for the final state and at most $2.5\times10^{-3}$ for the gradient with respect to the initial state. The differences between segmentation on and off are of the same order as, or smaller than, the errors that we measured in the direct kernel comparison above for the bf16 kernels against the fp32 FLA implementation. We did not compare against the fp32 FLA implementation at lengths beyond 8k.

\textbf{Serving path.} We measured the per-token NLL of 6 held-out documents of 4,096 tokens each in the training code (FlashSDA for SDA and the FLA KDA kernel for KDA), in the HF implementation and in vLLM. For these measurements, we used the step-5,500 checkpoints of the 35B KDA and SDA ($G=8$) models above, which were trained with different data and a different setup. In this paragraph, the HF implementation and vLLM are KDA implementations that take the grouped decay gate of SDA ($G=8$) after it is broadcast to the channels. vLLM ran the KDA prefill kernel instead of FlashSDA. This comparison therefore checks FlashSDA in the training code against these two KDA implementations. The difference in mean NLL among the training code, the HF implementation and vLLM is at most $5\times10^{-4}$ for both KDA and SDA ($G=8$), and the mean per-token $|\Delta|$ is about 0.03 (p99 about 0.2). This per-token $|\Delta|$ is the same size as the difference between the FLA KDA kernel and FlashSDA within the same training code (mean per-token $|\Delta|$ of 0.03, see the direct kernel comparison above). On held-out documents of length 64k, we compared only the HF implementation and vLLM, using the weights of the same models trained up to a 256k context. The NLL difference per position bin is at most $5\times10^{-4}$.

On the two models of \S\ref{sec:6.1}(ii), we compared the SGLang serving path with the training code, using the step-1,000 weights of the 8k stage. The SGLang serving path ran SDA ($G=8$) with the FlashSDA plugin and KDA with SGLang's KDA kernel. On 6 held-out documents of length 4k and 3 of length 16k, the difference in mean NLL between the training code and SGLang is at most $3\times10^{-4}$ for KDA and at most $9\times10^{-4}$ for SDA ($G=8$).

\end{document}